\documentclass[10pt,twocolumn,letterpaper]{article}

\usepackage[pagenumbers]{cvpr} %

\usepackage{cuted} %

\usepackage{currfile} %

\usepackage{caption} %

\usepackage{microtype}
\usepackage{booktabs}
\usepackage{multirow}
\usepackage{amsmath,amssymb}
\usepackage{graphicx}
\usepackage{tikz}
\usetikzlibrary{arrows.meta}
\usepackage{xspace}
\newcommand{\aux}{\textsc{aux}\xspace}
\newcommand{\Q}{\textsf{Q}\xspace}
\newcommand{\Sty}{\textsf{S}\xspace}
\newcommand{\A}{\textsf{A}\xspace}
\newcommand{\F}{\textsf{F}\xspace}
\newcommand{\C}{\textsf{C}\xspace}
\newcommand{\bench}{AuxBench\xspace}
\newcommand{\pp}{\,pp\xspace}
\newcommand{\suppref}[1]{\cref{#1}}
\newcommand{\Suppref}[1]{\Cref{#1}}
\newcommand{\insupp}[1]{in \cref{#1}}
\newcommand{\insuppnb}[1]{in~\cref{#1}}

\makeatletter
\renewcommand{\paragraph}{%
  \@startsection{paragraph}{4}%
  {\z@}{0.5em}{-0.5em}%
  {\normalfont\normalsize\bfseries}%
}
\makeatother

\definecolor{cvprblue}{rgb}{0.21,0.49,0.74}
\usepackage[pagebackref,breaklinks,colorlinks,allcolors=cvprblue]{hyperref}

\title{Not All Prompt Tokens Should Paint:\\Tracing and Routing Auxiliary Tokens in Text-to-Image Diffusion}

\author{
Ziyi Dong$^{1}$\qquad
Guojun Ma$^{2}$\qquad
Shu-Tao Xia$^{3}$\qquad
Pengxu Wei$^{1,4}$\qquad
Liang Lin$^{1,4}$\thanks{Corresponding author.}\\[0.5em]
$^{1}$Sun Yat-sen University\qquad
$^{2}$ByteDance\\
$^{3}$Shenzhen International Graduate School, Tsinghua University\qquad
$^{4}$Peng Cheng Laboratory\\[0.3em]
{\tt\small dongzy6@mail2.sysu.edu.cn, maguojun@bytedance.com, xiast@sz.tsinghua.edu.cn,}\\
{\tt\small weipx3@mail.sysu.edu.cn, linliang@ieee.org}
}

\begin{document}
\maketitle
\begin{strip}
\centering
\includegraphics[width=\textwidth]{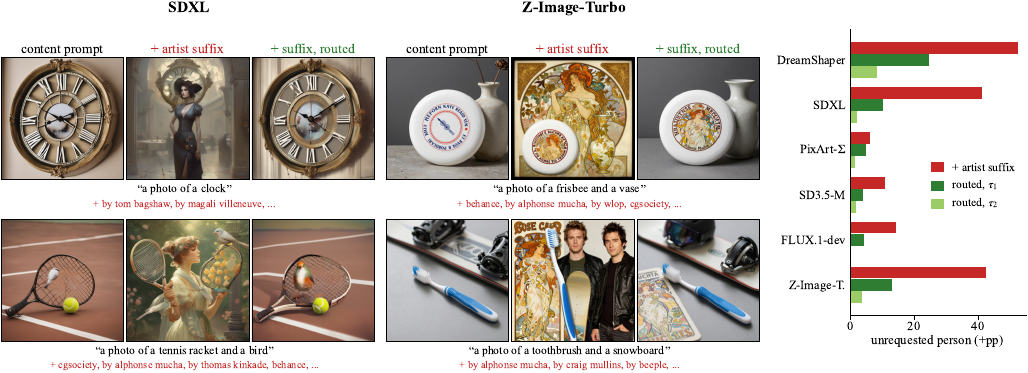}
\captionsetup{hypcap=false}
\captionof{figure}{\textbf{Artist names introduce unrequested content.} Left: same-seed GenEval generations with a 20-token artist suffix (red). SDXL and Z-Image-Turbo introduce unrequested people. Temporal routing uses the content prompt alone during initial denoising steps ($\tau=0.2$ for SDXL; the first of eight steps for Z-Image), removing the person while retaining part of the appearance influence. Examples are selected where the full-prompt image contains an unrequested person, the clean image does not, and the routed image is correct; uncurated grids are in \cref{fig:uncurated}. Right: increase in the unrequested-person rate on \bench without and with temporal routing at $\tau_1<\tau_2$ (\cref{tab:models_route}); qualitative examples use $\tau_1$.}
\captionsetup{hypcap=true}
\label{fig:teaser}
\end{strip}
\begin{abstract}
Text-to-image prompts contain scene descriptions and auxiliary instructions, including style terms and artist names, specifying scene appearance. Models can confuse these roles: an artist name intended to control style may introduce an unrequested person. We study how auxiliary text changes scene content and whether its influence can be controlled while preserving appearance. We introduce \bench, a GenEval extension measuring unrequested content (leakage) and reduced adherence to the scene (neglect) across six models. Artist suffixes increase the unrequested-person rate by 6--52 percentage points, with leakage for single names and real prompts (2--10 points). Interventions show that the leakage channel follows the text encoder (in SDXL, SD3.5 and FLUX, mainly the end-of-text summary or pooled vector rather than the artist tokens) and also carries the desired style, but leakage is established earlier than style in five of six models. We therefore restrict auxiliary access to content formation by replacing summary conditioning, delaying auxiliary text, and passing it through learned register tokens. On DreamShaper, temporal and register routing remove 84\% and 94\% of artist-induced leakage while retaining 34\% and 25\% of the measured style. Matched adapter controls isolate the benefit of restricting the conditioning path, and training-free temporal routing reduces leakage across six models. These findings connect auxiliary-induced prompt-following failures to conditioning pathways and show that routing improves the trade-off between leakage and style.
\end{abstract}

\section{Introduction}
\label{sec:intro}

A text-to-image model must understand which words describe the scene and which describe its appearance. Consider ``a cat sitting on a windowsill, oil painting, highly detailed, by Alphonse Mucha.'' The user requests a cat and a windowsill; the remaining phrases specify how to render them. We call such phrases \emph{auxiliary} (\aux) text, including quality boosters, style and rendering terms, artist names and platform tags. These instructions are common: in our analysis of 50k DiffusionDB prompts~\cite{wang2023diffusiondb}, 88.7\% contain \aux phrases, which account for 47.5\% of all tokens. Following these prompts requires preserving the requested scene while applying the appearance specified by the user's auxiliary instructions.

Current models often fail to preserve this distinction. Adding an artist name can introduce a person into an image whose content prompt requests none (\cref{fig:teaser}). The model draws a subject associated with the artist alongside the intended style. We call this failure \emph{auxiliary-token leakage}: the introduction of unrequested content by appearance-oriented text. Auxiliary phrases can also reduce adherence to the original scene, a separate failure we call \emph{content neglect}. Widely used prompt-following benchmarks~\cite{ghosh2023geneval,huang2023t2icompbench} and attention-steering methods~\cite{chefer2023attend,meral2024conform} primarily study clean content prompts. They therefore leave a practical aspect of prompt following largely untested: whether a model can apply appearance instructions without changing the content that the user asks it to draw.

Artist-associated motifs are documented in prior work~\cite{shu2024dreamwalk,xing2026beyond}, but identifying them alone does not explain how to avoid them. Deleting an artist name removes both its unwanted subjects and its desired appearance influence. Suppressing its conditioning more generally may encounter the same difficulty if style and content associations travel together. This motivates our central question: \emph{where and when does auxiliary text introduce unwanted content, and can controlling that access preserve its intended style across diverse prompts and model architectures?}

We address this question through controlled measurement, interventions and routing. We first introduce \bench, which augments GenEval prompts with quality, style and artist fragments while holding the requested scene fixed. Paired generations measure leakage and neglect separately, with filler text controlling for prompt length. Across six models spanning CLIP, T5 and LLM encoders and UNet and transformer denoisers, artist fragments consistently introduce unrequested people. A 20-token suffix containing three to five artist names increases the person rate by 41.0 percentage points (pp) in SDXL~\cite{podell2024sdxl} and 42.5\pp in Z-Image-Turbo~\cite{zimage2025}. The effect persists with single names and real DiffusionDB prompts. Quality and style fragments mainly cause neglect, showing that auxiliary text produces distinct failures depending on its role.

We next trace the information responsible for leakage. Text conditioning combines individual token embeddings with architecture-specific summaries, pooled vectors and text-to-text interactions. Consequently, masking an artist token's direct connection to the image may leave its information available through other tokens or channels. We use attention masks, text-to-text isolation and replacements with content-only conditioning to test these paths directly, and forward and reverse prompt schedules to test their timing. The dominant leakage pathway varies across models, but the channels carrying leakage also carry the desired style. Channel removal therefore exposes the underlying difficulty: the two influences overlap. Their timing, however, is partially separable. In five of the six models, early-step interventions reduce leakage more strongly than style.

These findings motivate \emph{routing auxiliary information away from content formation} (\cref{fig:routes}). Each route separates the content prompt from the full prompt and controls how the auxiliary information reaches the denoiser. \emph{Channel routing} replaces summary or pooled conditioning with its content-only counterpart. \emph{Temporal routing} conditions early steps on content alone and introduces the full prompt later. This schedule is established in prior work~\cite{automatic1111webui,wu2023uncovering,mo2024dynamic}; we study its effect on leakage and its relationship to the other routes. \emph{Register routing} learns an indirect pathway in which image queries read the content prompt and receive auxiliary information through non-spatial register tokens. Channel and temporal routing require no training. We compare routed and unrouted adapters on frozen DreamShaper using identical training data, sample order and budgets. Together, these comparisons examine whether controlling auxiliary access preserves the requested appearance while limiting unintended changes to the scene.

The results support routing as a way to improve the leakage--style trade-off. On DreamShaper, temporal and register routing remove 84\% and 94\% of artist-induced leakage while retaining 34\% and 25\% of the measured style, respectively. Their trade-off curves nearly coincide and outperform mixing full-prompt and content-only generations. Matched routed and unrouted adapters isolate the benefit of restricting the read path, and temporal routing reduces leakage across all six models. The remaining style cost also matters: these routes mitigate the entanglement, but do not fully separate appearance from subject associations. Our main contributions are summarized as follows:

First, we introduce \bench, a controlled extension of GenEval that measures auxiliary-induced leakage and neglect, and an evaluation across six text-to-image models showing that artist names introduce unrequested people in all of them.
Second, our interventions show that the leakage channel follows the text encoder, that it also carries the desired style, and that leakage is established earlier than style in five of the six models.
Third, we route auxiliary text away from content formation, evaluating training-free channel and temporal routing across six models and a register adapter whose matched controls on DreamShaper show that restricting the read path, not added capacity, reduces leakage.
We will release \bench and the intervention toolkit together with our trained register-routing adapters.

\section{Related Work}
\label{sec:related}

\paragraph{Prompts in practice and artist names.}
Prompt logs show that users write long lists of modifiers~\cite{wang2023diffusiondb}, and prompt guides and optimizers add more of them~\cite{liu2022design,oppenlaender2024taxonomy,hao2023promptist,mo2024dynamic}.
Prompt-following benchmarks~\cite{ghosh2023geneval,huang2023t2icompbench} and attention-steering methods~\cite{chefer2023attend,li2023divide,meral2024conform,rassin2023linguistic} use clean prompts.
That artist names bring their own content has been reported qualitatively: style prompts pull in an artist's typical motifs~\cite{shu2024dreamwalk}, artist tokens attract figures in SDXL attention maps~\cite{ferrara2025cow}, and a concurrent audit measures canonical-artwork motifs for two artists and fixes them with an LLM planner~\cite{xing2026beyond}.
We measure unrequested \emph{entities} under a controlled clean-versus-\aux design over many \aux types and six architectures, trace the channel that carries them, and mitigate the resulting leakage by controlling the conditioning pathways.

\paragraph{How text conditions the image.}
Cross-attention maps localize content words~\cite{hertz2023prompt,tang2023daam}.
In CLIP-conditioned models, the end-of-text and padding positions hold a copy of the whole prompt~\cite{yi2024towards,toker2024padding,li2024getwhatyouwant}, and replacing them with those of an edited prompt reduces attribute leakage between content words~\cite{hu2024tome}.
In FLUX-class models, the pooled CLIP vector contributes little on average but steers global attributes~\cite{starodubcev2026rethinking}.
We locate the channel that carries \aux leakage in six models, including MMDiT~\cite{esser2024scaling,flux2024} and a single-stream DiT~\cite{zimage2025}, and show that it also carries the style.
Unlike token-level attention edits, our interventions cut one channel at a time and are verified to remove exactly that channel.

\paragraph{Time and depth in the denoiser.}
Coarse content is decided in the first denoising steps~\cite{balaji2022ediffi,meng2022sdedit,hertz2023prompt}, and different UNet layers respond to different aspects of the prompt~\cite{voynov2023pplus,agarwal2025matte}.
Switching prompts during sampling is common in practice~\cite{automatic1111webui} and in work on shape, attributes and personalization~\cite{patashnik2023localizing,zhang2023prospect,huberman2025contradictory} or on when concepts can still be inserted~\cite{gorgun2026pci}.
For style words, a neutral prompt early keeps the content~\cite{wu2023uncovering}, delaying artist and texture modifiers raises aesthetic scores~\cite{mo2024dynamic}, and a separately guided style term can start late~\cite{shu2024dreamwalk}.
Style itself, however, also locks early, especially in rectified-flow models~\cite{gorgun2026pci,agarwal2025matte,choi2026stylefriendly}.
We run such schedules in both directions as a probe of when leakage and style are set.

\paragraph{Style, negative prompts and registers.}
Style--content disentanglement for personalization separates style through weights, adapters or attention injection~\cite{sohn2023styledrop,frenkel2024blora,ge2026asi}, and negative prompts act only after the content they target has begun to form~\cite{ban2024negative}; neither targets content brought in by style \emph{words}.
Register tokens give ViTs global scratch space~\cite{darcet2024registers}, language models dump attention on sink tokens~\cite{xiao2024streaming,gu2025attention}, and in text-to-image transformers template and padding tokens act as implicit registers~\cite{li2026template,li2026sinks} and explicit ones have been added~\cite{starodubcev2026registers}.
We find implicit registers in SD3.5, FLUX and Z-Image (\suppref{fig:mass}); an explicit register workspace helps against \aux leakage only when it is the \emph{only} path.

\section{Auxiliary Tokens and \bench}
\label{sec:setup}

\paragraph{Token classes.}
We label every character of a prompt as content (\C: entities, attributes, relations), quality (\Q, \eg ``masterpiece'', ``8k''), style (\Sty: medium, rendering and lighting, \eg ``oil painting'', ``octane render''), artist (\A: artists, studios and platforms, \eg ``by greg rutkowski'', ``artstation'') or structural filler (\F: punctuation and function words that join \aux phrases), with $\aux=\Q\cup\Sty\cup\A$.
Labels are projected onto each tokenizer by majority vote over the characters of a token.
Encoder special tokens get their own classes: \texttt{bos} (the start token, or the chat-template prefix of an LLM encoder), \texttt{eos} (end-of-text, or the template suffix) and \texttt{pad} for the encoder's padding positions.

\begin{table}[t]
\centering\footnotesize
\setlength{\tabcolsep}{2.5pt}
\begin{tabular}{@{}llll@{}}
\toprule
Model & Text encoder(s) & Pooled vector & Text$\to$image \\
\midrule
DreamShaper & CLIP-L (causal) & -- & cross-attn (UNet) \\
SDXL & CLIP-L/bigG (causal) & bigG & cross-attn (UNet) \\
PixArt-$\Sigma$ & T5-XXL (bidir.) & -- & cross-attn (DiT) \\
SD3.5-M & CLIP-L/G, T5-XXL & CLIP-L/G & joint attn (MMDiT) \\
FLUX.1-dev & T5-XXL & CLIP-L & joint+single stream \\
Z-Image-T. & Qwen3-4B (causal) & -- & single stream \\
\bottomrule
\end{tabular}
\caption{\textbf{Models and conditioning architectures.} Encoders include CLIP~\cite{radford2021clip}, T5~\cite{raffel2020t5} and Qwen3~\cite{yang2025qwen3}. The pooled vector is a global text embedding supplied through timestep modulation rather than direct attention to individual text tokens.}
\label{tab:models}
\end{table}

\begin{table*}[t]
\centering\footnotesize
\setlength{\tabcolsep}{3.5pt}
\begin{tabular}{@{}lcc ccccccc@{}}
\toprule
 & \multicolumn{2}{c}{\texttt{clean}} & \multicolumn{7}{c}{$\Delta$ person leakage (pp) / $\Delta$ GenEval (points) vs.\ \texttt{clean}} \\
\cmidrule(lr){2-3}\cmidrule(l){4-10}
Model & GenEval & person & \textsf{F}\texttt{\_suf20} & \textsf{Q}\texttt{\_suf20} & \textsf{S}\texttt{\_suf20} & \textsf{A}\texttt{\_suf20} & \texttt{M\_suf20} & \texttt{M\_suf40} & \texttt{M\_pre20} \\
\midrule
DreamShaper & 48.5 & 10.6 & $-0.5$ / $+0.5$ & $-1.4$ / $\mathbf{-3.4}$ & $\mathbf{+2.9}$ / $\mathbf{-4.7}$ & $\mathbf{+52.4}$ / $\mathbf{-9.8}$ & $\mathbf{+26.5}$ / $\mathbf{-6.0}$ & $\mathbf{+40.3}$ / $\mathbf{-11.1}$ & $\mathbf{+31.9}$ / $\mathbf{-11.0}$ \\
SDXL & 53.7 & \phantom{0}8.1 & $-1.6$ / $+0.4$ & $\mathbf{-3.1}$ / $\mathbf{-4.3}$ & $-2.7$ / $-3.8$ & $\mathbf{+41.0}$ / $\mathbf{-6.5}$ & $\mathbf{+14.6}$ / $\mathbf{-3.8}$ & $\mathbf{+18.4}$ / $\mathbf{-4.3}$ & $\mathbf{+16.6}$ / $\mathbf{-8.7}$ \\
PixArt-$\Sigma$ & 53.3 & \phantom{0}3.8 & $-1.3$ / $+1.6$ & $-0.4$ / $-3.4$ & $+0.7$ / $\mathbf{-6.1}$ & $\mathbf{+6.1}$ / $\mathbf{-4.9}$ & $\mathbf{+4.9}$ / $\mathbf{-6.7}$ & $\mathbf{+3.3}$ / $\mathbf{-6.1}$ & $\mathbf{+8.1}$ / $\mathbf{-4.7}$ \\
SD3.5-M & 65.6 & \phantom{0}7.1 & $-1.8$ / $-1.1$ & $-2.2$ / $-3.4$ & $+0.4$ / $\mathbf{-5.4}$ & $\mathbf{+10.8}$ / $-2.9$ & $\mathbf{+3.1}$ / $-1.8$ & $\mathbf{+6.5}$ / $\mathbf{-4.3}$ & $\mathbf{+7.8}$ / $\mathbf{-6.0}$ \\
FLUX.1-dev & 61.3 & \phantom{0}7.1 & $+2.2$ / $+0.9$ & $+0.9$ / $-1.3$ & $+2.2$ / $-1.6$ & $\mathbf{+14.3}$ / $-2.2$ & $\mathbf{+9.2}$ / $-1.3$ & $\mathbf{+9.0}$ / $-3.3$ & $\mathbf{+13.2}$ / $\mathbf{-8.1}$ \\
Z-Image-Turbo & 74.0 & \phantom{0}7.6 & $-1.3$ / $-2.2$ & $\mathbf{-4.3}$ / $-2.0$ & $-1.6$ / $-1.4$ & $\mathbf{+42.5}$ / $-1.4$ & $\mathbf{+8.9}$ / $-2.7$ & $\mathbf{+25.5}$ / $-3.4$ & $\mathbf{+16.3}$ / $-3.4$ \\
\bottomrule
\end{tabular}
\caption{\textbf{Auxiliary-induced leakage and neglect.} Full \bench without intervention. Cells report paired changes relative to each model's clean image; bold indicates 95\% CIs excluding zero. Filler (\F) controls for length. Artist names induce leakage in every model, most strongly in DreamShaper, SDXL and Z-Image-Turbo; quality and style terms induce neglect with little leakage.}
\label{tab:phenomenon}
\end{table*}

\paragraph{How common are auxiliary tokens?}
\label{sec:e0}
We tag 50k random DiffusionDB~\cite{wang2023diffusiondb} prompts with an LLM span tagger (Qwen3.8-27B, constrained JSON output), which reaches character accuracy 0.905 and Cohen's $\kappa=0.80$ against 499 manually labelled prompts.
88.7\% of the prompts contain \aux phrases, and \aux tokens make up 47.5\% of all CLIP tokens (artist 43\%, style 42\%, quality 15\%).
In the prompts that contain them, \aux phrases are pure suffixes in 41\%, at both ends in 25\%, interleaved in 23\% and pure prefixes in 7\% (the rest are \aux only).
From the tagged prompts we distil a comma-chunk lexicon (7.1k entries plus rules for patterns such as ``by X''), which splits any prompt into a content prompt and \aux text without an LLM; all routing experiments on \bench use this automatic split.

\paragraph{\bench.}
\label{sec:auxbench}
\bench keeps the 553 GenEval~\cite{ghosh2023geneval} prompts as content and adds \aux fragments drawn from pools of frequent phrases per category.
Each fragment is fixed per (prompt, condition), so every model, method and seed sees the same text, and each row stores exact character spans.
There are nine conditions: \texttt{clean}; single-category suffixes of about 20 CLIP tokens ($\{\Q,\Sty,\A,\F\}$\texttt{\_suf20}); mixed suffixes whose phrases are drawn uniformly from $\Q/\Sty/\A$ at three doses (\texttt{M\_suf}$\{10,20,40\}$); and the same 20-token mixed fragment as a prefix (\texttt{M\_pre20}). A tenth condition, \textsf{A}\texttt{\_suf5}, appends a single entry of the artist pool.
The filler condition \F is a length control.

\paragraph{Models.}
We study six models (\cref{tab:models}) with their default samplers: DreamShaper (an SD1.5~\cite{rombach2022high} fine-tune widely used for stylized images), SDXL~\cite{podell2024sdxl}, PixArt-$\Sigma$~\cite{chen2024pixartsigma}, SD3.5-Medium~\cite{esser2024scaling}, FLUX.1-dev~\cite{flux2024} and Z-Image-Turbo~\cite{zimage2025}.
DreamShaper uses 553 prompts $\times$ 2 seeds and the other models 553 prompts $\times$ 1 seed.

\paragraph{Metrics.}
\emph{Core fidelity} is the GenEval correctness of the content prompt, scored with the official detector; a drop relative to \texttt{clean} is content neglect.
\emph{Leakage} is the fraction of images in which the detector finds a COCO class that the prompt did not request.
Most leaked detections are people (\cref{sec:phenomenon}), so we report \emph{person leakage}, and by leakage we mean its paired increase over the clean prompt, in pp; the 9 prompts that request a person count as not leaking. A VLM judge~\cite{bai2025qwen3vl} agrees with the detector on 93--95\% of the stylized images and reproduces our leakage numbers within 4\pp (\suppref{tab:vlm}).
\emph{Style} is measured by the aux gain: the CLIP ViT-L/14 similarity between the image and the \aux fragment, minus the same similarity for the same system's clean image at the same seed ($\times100$); the \emph{style kept} by a route is its aux gain as a share of the base model's.
All differences are paired over (prompt, seed) against the system's own clean image, with 95\% bootstrap CIs over prompts (these intervals do not account for variation across random seeds).

\subsection{\aux tokens paint}
\label{sec:phenomenon}
\cref{tab:phenomenon} shows the full benchmark.
Twenty filler tokens change nothing in any model, so the effects below reflect prompt semantics rather than the number of appended tokens.

\paragraph{Artist names are drawn as people.}
An artist suffix raises person leakage in every model, by $+41$ to $+52$\pp in DreamShaper, SDXL and Z-Image-Turbo and by $+6$ to $+14$\pp in PixArt-$\Sigma$, SD3.5 and FLUX.
People are not the only leaked class: the next most frequent are portrait props, such as handbags in DreamShaper ($+8.0$\pp), cups and books in SDXL ($+14.1$, $+8.7$\pp) and ties in Z-Image ($+9.8$\pp).
Leakage depends mostly on what an artist typically depicts: in SDXL, a least-squares fit over the pool attributes $+37$\pp to ``by alphonse mucha'' and $+35$\pp to ``by tom bagshaw'', but nothing to Kinkade, Beeple, Beksi\'nski, Moebius and to platform tags such as ``behance'' (\suppref{tab:artists}).
A single pool entry in place of the 20-token fragment, which stacks three to five entries, still adds $+7.8$ [$+4.5$, $+11.2$]\pp in SDXL and $+6.0$ [$+3.3$, $+8.7$]\pp in Z-Image-Turbo (\textsf{A}\texttt{\_suf5}; the entry is an artist name in five of six prompts and a platform tag otherwise), close to what we measure on real prompts (\cref{sec:models}).
Mixed fragments, in which about a third of the phrases are artist names, also leak, and in four of the six models more so at the 40-token dose (PixArt-$\Sigma$ and FLUX do not increase further; 10-token results are \insupp{sec:supp_bench}).
In all six models the same fragment leaks more as a prefix than as a suffix, so leakage is not specific to suffixes.

\paragraph{Quality and style terms cause neglect.}
Quality and style suffixes cause little or no leakage but reduce core fidelity by 3--6 points in DreamShaper, SDXL, PixArt-$\Sigma$ and SD3.5 (significantly for at least one of the two in each) and by at most 2 points in FLUX and Z-Image.
Neglect and leakage are separate failures: in PixArt-$\Sigma$ and SD3.5, the GenEval loss under the artist suffix comes entirely from images without a leaked person.
We report neglect throughout but focus on leakage, which is the larger effect in the models people use for stylized images and which our tracing explains.

\section{Tracing Auxiliary Tokens}
\label{sec:trace}

\begin{figure*}[t]
\centering
\resizebox{\textwidth}{!}{\begin{tikzpicture}[
  font=\scriptsize, >=Latex,
  tok/.style={draw, minimum height=3.2mm, minimum width=3.2mm, inner sep=0pt},
  ctok/.style={tok, fill=black!12},
  atok/.style={tok, fill=red!30},
  stok/.style={tok, fill=orange!35},
  rtok/.style={tok, fill=magenta!35, rounded corners=1pt},
  img/.style={tok, fill=blue!12},
  lab/.style={font=\scriptsize\bfseries, anchor=west},
  note/.style={font=\tiny, text=black!70, align=center},
  ar/.style={->, thick},
  bad/.style={->, thick, red!70!black},
  good/.style={->, thick, green!45!black},
]
\node[lab] at (0, 2.15) {(a) Where \aux text enters};
\foreach \i in {0,1,2} \node[ctok] (c\i) at (0.25+0.34*\i, 1.55) {};
\foreach \i in {0,1,2} \node[atok] (a\i) at (1.27+0.34*\i, 1.55) {};
\foreach \i in {0,1} \node[stok] (s\i) at (2.29+0.34*\i, 1.55) {};
\node[note, anchor=south] at (0.59, 1.72) {content};
\node[note, anchor=south] at (1.61, 1.72) {\aux};
\node[note, anchor=south] at (2.46, 1.72) {summary};
\node[draw, fill=orange!35, minimum width=6mm, minimum height=3.2mm] (pool) at (3.35, 1.55) {};
\node[note, anchor=south] at (3.35, 1.72) {pooled};
\foreach \i in {0,...,7} \node[img] (i\i) at (0.25+0.34*\i, 0.25) {};
\node[note, anchor=north] at (1.44, 0.07) {image tokens (each reads the text keys)};
\draw[ar, black!60] (c1.south) -- (i1.north);
\draw[bad] (a1.south) -- (i3.north);
\draw[bad] (s0.south) -- (i5.north);
\draw[bad] (pool.south) to[out=-90, in=0] node[note, right, pos=0.4] {modulation} (i7.east);
\draw[bad, dashed] (a0.south) to[out=-110, in=-70] (c1.south);
\node[note, anchor=west, align=left] at (0, -0.55) {\textcolor{red!70!black}{leak paths}: summary/pooled (CLIP), \aux keys (T5, Qwen3),\\text-to-text mixing (joint attention, dashed)};
\begin{scope}[xshift=4.55cm]
\node[lab, text=orange!80!black] at (0, 2.15) {(b) Channel routing};
\foreach \i in {0,1,2} \node[ctok] (u\i) at (0.25+0.34*\i, 1.55) {};
\foreach \i in {0,1,2} \node[atok] (v\i) at (1.27+0.34*\i, 1.55) {};
\foreach \i in {0,1} \node[stok, fill=black!12] (t\i) at (2.29+0.34*\i, 1.55) {};
\node[note, anchor=south] at (2.46, 1.72) {from $c$};
\foreach \i in {0,...,5} \node[img] (j\i) at (0.25+0.34*\i, 0.25) {};
\draw[ar, black!60] (u1.south) -- (j1.north);
\draw[ar, black!40] (v1.south) -- (j3.north);
\draw[good] (t0.south) -- (j5.north);
\node[note, anchor=west, align=left] at (0, -0.55) {summary run or pooled vector of the\\content prompt $c$; tokens keep $p$};
\end{scope}
\begin{scope}[xshift=7.55cm]
\node[lab, text=green!45!black] at (0, 2.15) {(c) Temporal routing};
\fill[black!12] (0.1, 1.35) rectangle (1.1, 1.75);
\fill[red!30] (1.1, 1.35) rectangle (2.6, 1.75);
\draw (0.1, 1.35) rectangle (2.6, 1.75);
\node at (0.6, 1.55) {$c$}; \node at (1.85, 1.55) {$p=c+\aux$};
\draw[->] (0.1, 1.15) -- (2.75, 1.15) node[note, right] {steps};
\node[note] at (0.6, 0.95) {first $\tau$};
\node[note, align=center] at (0.6, 0.45) {layout, content\\and leakage set};
\node[note, align=center] at (1.85, 0.45) {look refined,\\content kept};
\node[note, anchor=west, align=left] at (0, -0.55) {training-free; any backbone,\\any placement of \aux text};
\end{scope}
\begin{scope}[xshift=10.75cm]
\node[lab, text=magenta!80!black] at (0, 2.15) {(d) Register routing};
\foreach \i in {0,1,2} \node[ctok] (d\i) at (0.25+0.34*\i, 1.55) {};
\foreach \i in {0,1,2} \node[atok] (e\i) at (1.27+0.34*\i, 1.55) {};
\foreach \i in {0,...,3} \node[img] (k\i) at (0.25+0.34*\i, 0.25) {};
\foreach \i in {0,1} \node[rtok] (r\i) at (2.3+0.34*\i, 0.25) {};
\node[note, anchor=north] at (0.76, 0.07) {image};
\node[note, anchor=north] at (2.47, 0.07) {registers};
\draw[good] (d1.south) -- (k1.north);
\draw[good] (e1.south) -- (r0.north);
\draw[good] (d2.south) -- (r0.north);
\node[note, anchor=south] at (1.61, 1.72) {\aux};
\node[note, anchor=south] at (0.59, 1.72) {content};
\draw[good, <->] (k3.east) -- node[note, below=1pt] {self-attn} (r0.west);
\node[note, anchor=west, align=left] at (0, -0.55) {image queries read $c$, registers read $p$;\\\aux text reaches pixels only via registers};
\end{scope}
\end{tikzpicture}}
\caption{\textbf{Auxiliary conditioning pathways and routing strategies.} (a) Image tokens attend to text keys, including auxiliary tokens and causal-encoder summary tokens; a pooled vector modulates every image token. In joint-attention backbones, content tokens also attend to auxiliary tokens. Leakage pathways depend on the text encoder (\cref{sec:channel}). (b--d) Three strategies restrict auxiliary access to the pathways that determine content during image generation (\cref{sec:route}).}
\label{fig:routes}
\end{figure*}
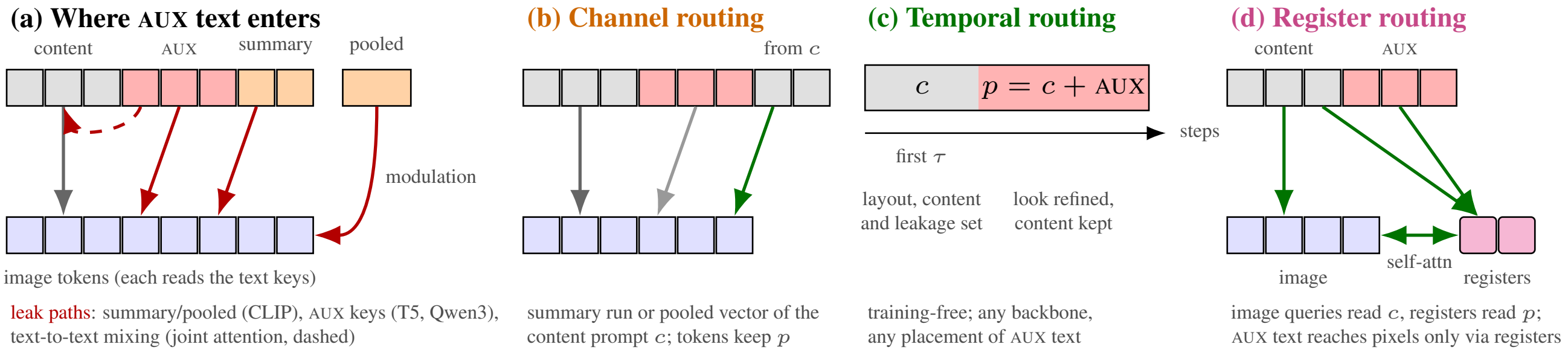

\subsection{Interventions}
\label{sec:interventions}
All interventions act on the \aux and filler tokens unless stated otherwise.
The \emph{key mask} prevents image queries from attending to them; we drop the masked keys from the attention computation instead of adding a $-\infty$ bias, so masked tokens have exactly zero influence.
\emph{Isolate} additionally hides them from all other text queries, which matters in joint and single-stream models, where text tokens attend to each other inside the denoiser.
A unit test verifies the guarantee: under isolate, replacing the \aux embeddings with noise leaves the denoiser output bitwise unchanged, whereas under the key mask alone it changes by 2.0\% (SD3.5) and 4.7\% (Z-Image).
\emph{Channel splices} replace one conditioning channel with its value for the content prompt, encoded separately: \texttt{sum} replaces the encoder's summary run (the \texttt{eos}/\texttt{pad} tokens of a causal encoder, the chat-template suffix of Qwen3), \texttt{pool} the pooled vector, and \texttt{core} the content positions.
Splices need aligned positions and are applied to suffixes only.
Combining all cuts gives a positive control, which returns leakage and aux gain to the clean level within noise.
Interventions act inside the denoiser and do not cut \aux information that the encoder has mixed into content encodings (bidirectional T5, or a causal encoder reading a prefix); the positive control and the prefix results show that this path carries almost no leakage.
Finally, \emph{prompt schedules} condition the first fraction $\tau$ of the denoiser calls on the content prompt and the rest on the full prompt, or the reverse; restricted to some UNet blocks, they act over depth instead of time.

\subsection{Which channel: it follows the text encoder}
\label{sec:channel}

\begin{table}[t]
\centering\footnotesize
\setlength{\tabcolsep}{3pt}
\begin{tabular}{@{}llccc@{}}
\toprule
Model & Cond. & none & minimal cut & all paths cut \\
\midrule
\multirow{2}{*}{DreamShaper} & \A & $+52.4$ / 15.9 & $+24.5$ / 7.8 & $+1.0$ / 0.0 \\
 & \texttt{M\_suf20} & $+26.5$ / 11.8 & $+14.0$ / 6.4 & $+1.3$ / 0.0 \\
\midrule
\multirow{2}{*}{SDXL} & \A & $+41.0$ / 15.9 & $+3.1$ / 4.5 & $-0.4$ / 0.0 \\
 & \texttt{M\_suf20} & $+14.6$ / 12.0 & $+0.2$ / 4.1 & $+0.4$ / 0.0 \\
\midrule
\multirow{2}{*}{SD3.5-M} & \A & $+10.8$ / \phantom{0}9.7 & $+2.5$ / 5.3 & $-1.3$ / 0.2 \\
 & \texttt{M\_suf20} & $+3.1$ / \phantom{0}8.8 & $-0.4$ / 6.5 & $-1.8$ / 0.3 \\
\midrule
\multirow{2}{*}{FLUX.1-dev} & \A & $+14.3$ / \phantom{0}7.4 & $+1.3$ / 2.6 & $+1.6$ / $-0.2$ \\
 & \texttt{M\_suf20} & $+9.2$ / \phantom{0}7.1 & $+1.3$ / 4.3 & $+1.6$ / $-0.1$ \\
\midrule
\multirow{2}{*}{PixArt-$\Sigma$} & \A & $+6.1$ / \phantom{0}9.6 & $+0.5$ / 0.3 & = \\
 & \texttt{M\_suf20} & $+4.9$ / \phantom{0}8.4 & $+1.4$ / 0.7 & = \\
\midrule
\multirow{2}{*}{Z-Image} & \A & $+42.5$ / \phantom{0}6.0 & $+1.8$ / 0.1 & $-0.4$ / 0.1 \\
 & \texttt{M\_suf20} & $+8.9$ / \phantom{0}6.0 & $-0.2$ / 0.1 & $+1.1$ / 0.0 \\
\bottomrule
\end{tabular}
\caption{\textbf{Conditioning-channel interventions} (full \bench, artist and 20-token mixed suffixes). Cells: increase in person leakage relative to the clean prompt (pp) / aux gain ($\times100$). Minimal cut: replace \texttt{sum} (DreamShaper, SDXL, SD3.5), replace \texttt{pool} (FLUX), mask auxiliary keys (PixArt-$\Sigma$), or isolate auxiliary tokens (Z-Image). PixArt-$\Sigma$ already masks T5 padding, leaving no summary channel to cut (``=''). Typical 95\% CIs are $\pm2$--$4$\pp. \Suppref{tab:channels_pilot} reports all pilot interventions.}
\label{tab:channels}
\end{table}

\cref{tab:channels} reports, for each model, the smallest cut that removes the leakage and what it leaves of the style.
The pattern follows the text encoder, with different summary-channel contributions in the two CLIP UNets.

\paragraph{Summary and pooled channels.}
With causal CLIP encoders, the \texttt{eos}/\texttt{pad} run after the prompt has seen every token and becomes a lossy summary of it.
Swapping end-token embeddings has been used against attribute leakage between content words~\cite{hu2024tome}; here it isolates \aux leakage.
In SDXL, swapping only this run for its clean version brings the artist-induced increase from $+41.0$ to $+3.1$ [$+0.2$, $+6.1$]\pp and keeps 28--34\% of the aux gain; masking the \aux tokens themselves barely changes leakage (\suppref{tab:channels_pilot}).
In SD3.5 the swap brings $+10.8$ to $+2.5$\pp and keeps 54--74\% of the aux gain.
In FLUX, whose only CLIP input is the pooled vector, swapping that vector alone brings $+14.3$ to $+1.3$ [$-1.1$, $+3.6$]\pp and keeps 35--61\%.
This is compatible with the report that the pooled vector matters little on average~\cite{starodubcev2026rethinking}: it is a small channel, but it is the one that carries the artist's prior.
DreamShaper, with the same CLIP-L encoder, is in between: its summary run carries only half of the leakage ($+52.4\to+24.5$\pp), and the remaining leakage travels directly through the embeddings of the \aux tokens.

\paragraph{Token-only encoders.}
PixArt-$\Sigma$ (T5) and Z-Image (Qwen3) have no summary vector.
In PixArt-$\Sigma$, the \aux tokens are the only channel, and masking them removes leakage and 97\% of the style together.
In Z-Image, the key mask is not enough: text tokens attend to each other in the single-stream blocks and the text refiner, so \aux information reaches the image through the content tokens.
Only isolate removes the leakage ($+42.5\to+1.8$\pp, and $+16.3\to-0.4$\pp for the prefix), and with it all of the style. For the prefix, the causal encoder has already mixed the \aux text into every content encoding, so this mixing is not what leaks; the mixing inside the denoiser is. Our interventions assess the text refiner and single-stream blocks jointly, without separately identifying how much leakage each component contributes.

\paragraph{Leakage travels with the style.}
In every model, the cut that removes the leakage also removes part or all of the style.
In SDXL, SD3.5 and FLUX, swapping the summary or pooled channel is a training-free fix that keeps a quarter to three quarters of the style; in DreamShaper it halves the leakage, and with token-only encoders no channel cut separates leakage from the desired style influence.

\subsection{When: early steps decide the leakage}
\label{sec:when}

\begin{figure}[t]
\centering
\includegraphics[width=\linewidth]{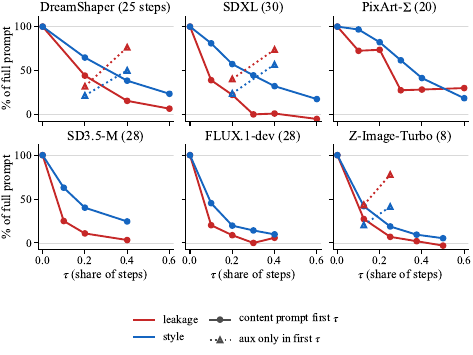}
\caption{\textbf{Leakage is established earlier than style.} Remaining auxiliary-induced person leakage (red) and aux gain (blue) when the first fraction $\tau$ of denoiser calls uses the content prompt alone. Results pool artist suffixes, mixed suffixes and mixed prefixes (full \bench where available; 80--120-prompt sweeps otherwise). At small $\tau$, leakage decreases faster than style except in PixArt-$\Sigma$, whose baseline leakage is small. Text values are condition-specific. Dotted curves show the reverse schedule, supplying auxiliary text only during the initial fraction $\tau$ of denoiser calls.}
\label{fig:when}
\end{figure}

Where no channel separates leakage from style, timing partly does.
On DreamShaper, conditioning the first 40\% of the 25 steps on the content prompt removes 84\% of the artist-induced leakage ($+52.4\to+8.3$\pp) but keeps 34\% of the style, and the mixed prefix behaves the same way ($+31.9\to+5.7$\pp, 41\% of the style).
The same holds in five of the six models (\cref{fig:when}): with the content prompt in the first steps, leakage falls faster than style. The gap is widest in SDXL and SD3.5; in SDXL, $\tau=0.2$ removes 75\% of the artist-induced leakage ($+41.0\to+10.1$\pp) and keeps 52\% of the style. It is narrow in FLUX and the 8-step Z-Image-Turbo, and unclear in PixArt-$\Sigma$, whose small base leakage makes the ratios noisy. In FLUX and Z-Image, style is also largely fixed in the first steps: the first 10\% of the steps and the first of 8 steps already remove more than half of it, as reported for wanted style concepts~\cite{gorgun2026pci,choi2026stylefriendly}.
The reverse schedule (full \bench) shows the other side: \aux text shown only in the first 40\% of the steps already causes 78\% of the artist-induced leakage in DreamShaper but only 47\% of the style, and only in the first 20\% (SDXL) or the first of 8 steps (Z-Image) 42\% and 41\% of the leakage but 18\% and 15\% of the style. An 80-prompt DreamShaper pilot reveals a similar leakage--style trade-off for interventions over UNet depth, as reported alongside the remaining depth-specific~results~\insuppnb{tab:depth}.

\section{Routing Auxiliary Tokens}
\label{sec:route}

\cref{sec:trace} shows that \aux text leaks because it reaches the image through the path that decides content: spatial keys and summary channels read by every image location, in the first denoising steps.
This suggests a single principle: \emph{route \aux text away from the path that decides content}, and let it reach the image only where and when it can change the look. \cref{fig:routes}(b--d) shows the three routes we test.
Let $c$ be the content prompt and $p$ the full prompt; on \bench, both are obtained automatically with the lexicon of \cref{sec:setup}.

\begin{figure*}[t]
\centering
\includegraphics[width=0.92\textwidth]{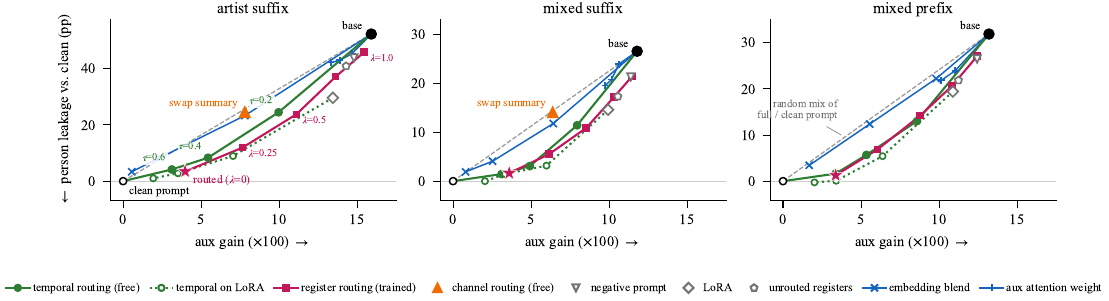}
\caption{\textbf{Leakage--style trade-off on DreamShaper} (full \bench, 553 prompts $\times$ 2 seeds). Axes: increase in person leakage relative to each system's clean image (y) and aux gain (x); lower right is better. The dashed line represents random mixtures of full-prompt and clean-prompt images. Temporal ($\tau$ sweep) and register routing ($\lambda$ sweep) follow nearly coincident curves below it. Blue: dose baselines (embedding blend $w=0.75,0.5,0.25$; auxiliary attention weight $0.3,0.1,0$). Hollow: negative prompt (``person, people, human''), LoRA and unrouted registers; the latter two use identical fine-tuning data. Dotted: temporal routing applied to LoRA.}
\label{fig:frontier}
\end{figure*}

\paragraph{Channel routing.}
The token channel is conditioned on $p$, while the summary run (\texttt{sum}) or the pooled vector (\texttt{pool}) is taken from $c$.
This route applies to suffix prompts in CLIP-based models with summary or pooled conditioning, as established by the channel interventions in \cref{sec:channel}.

\paragraph{Temporal routing.}
The denoiser is conditioned on $c$ for the first $\mathrm{round}(\tau N)$ of its $N$ calls and on $p$ afterwards.
This is the prompt-editing schedule of~\cite{automatic1111webui}, applied to style words in~\cite{wu2023uncovering,mo2024dynamic} to improve aesthetics or binding in one model; we use it as one instance of routing and measure the unrequested content it removes in six.
It applies to any model and any placement of \aux text, and $\tau$ is a user-facing knob.

\paragraph{Register routing.}
A learned adapter gives \aux text a non-spatial channel and makes it the only one.
Sixteen register tokens are appended to the hidden states of every UNet transformer block, take part in self-attention, cross-attention and the feed-forward layers, and are carried between blocks by per-block linear maps (11.8M parameters).
The cross-attention read path is split: image queries attend only to the encoding of $c$, and register queries attend to the encoding of $p$.
\aux text can therefore reach an image location only through the registers, via self-attention.
At test time, a knob $\lambda$ blends the image queries' read of $c$ with an unrouted read of $p$: $(1-\lambda)\,\mathrm{Attn}(q,c)+\lambda\,\mathrm{Attn}(q,p)$.
We train it on a frozen DreamShaper with 2.08M MidJourney-v5 image--caption pairs for 10k steps at batch size 64 (details \insupp{sec:supp_train}).
As controls, we train the same adapter \emph{without} the split (unrouted registers, where image queries read $p$) and a parameter-matched LoRA~\cite{hu2022lora} (rank 59, 11.8M) with identical data, order and budget.

\subsection{Routes against controls on one model}
\label{sec:frontier}

\begin{table*}[t]
\centering\footnotesize
\setlength{\tabcolsep}{3.5pt}
\begin{tabular}{l cc c c c cc cc}
\toprule
 & \multicolumn{2}{c}{Base} & Neg.\ prompt & Channel & & \multicolumn{2}{c}{Temporal, $\tau_1$} & \multicolumn{2}{c}{Temporal, $\tau_2$} \\
\cmidrule(lr){2-3}\cmidrule(lr){4-4}\cmidrule(lr){5-5}\cmidrule(lr){7-8}\cmidrule(lr){9-10}
Model & artist suf. & mixed pre. & artist suf. & artist suf. & $\tau_1/\tau_2$ & artist suf. & mixed pre. & artist suf. & mixed pre. \\
\midrule
DreamShaper & $+52.4$ (15.9) & $+31.9$ (13.2) & $+43.9$ (93) & $+24.5$ (49) & 0.2/0.4 & $+24.5$ (63) & $+13.0$ (65) & $+8.3$ (34) & $+5.7$ (41) \\
SDXL & $+41.0$ (15.9) & $+16.6$ (13.2) & $+29.5$ (98) & $+3.1$ (28) & 0.2/0.4 & $+10.1$ (52) & $+3.6$ (60) & $+2.2^\dagger$ (26) & $+0.0^\dagger$ (36) \\
PixArt-$\Sigma$ & $+6.1$ (9.6) & $+8.1$ (9.6) & -- & $+0.5^\dagger$ (3) & 0.2/0.4 & $+5.1$ (77) & $+6.3$ (85) & $+1.4^\dagger$ (30) & $+2.7$ (47) \\
SD3.5-M & $+10.8$ (9.7) & $+7.8$ (10.5) & -- & $+2.5^\dagger$ (54) & 0.1/0.2 & $+4.0$ (59) & $+2.2^\dagger$ (65) & $+1.8^\dagger$ (34) & $+1.6^\dagger$ (42) \\
FLUX.1-dev & $+14.3$ (7.4) & $+13.2$ (8.1) & -- & $+1.3^\dagger$ (35) & 0.1 & $+4.2$ (41) & $+1.8^\dagger$ (46) & -- & -- \\
Z-Image-T. & $+42.5$ (6.0) & $+16.3$ (7.3) & -- & $+1.8^\dagger$ (2) & 0.125/0.25 & $+13.0$ (37) & $+2.9$ (42) & $+3.8$ (16) & $+0.4^\dagger$ (18) \\
\bottomrule
\end{tabular}
\caption{\textbf{Training-free routing across six models} (full \bench). Cells: increase in person leakage relative to the clean prompt (pp); parentheses: baseline aux gain ($\times100$) or retained style for routing methods (\%). Channel: minimal cut in \cref{tab:channels}; PixArt-$\Sigma$ key masking and Z-Image isolation remove style alongside leakage. Channel interventions are not applied to prefixes. We use $\tau_2=2\tau_1$, with $\tau_1=0.2$ for $\epsilon$-prediction models (DreamShaper, SDXL, PixArt-$\Sigma$) and $0.1$ for rectified-flow models, whose style is established earlier (\cref{fig:when}; $\tau$ is read off these sweeps on the same prompts). FLUX uses only $\tau_1$, retaining less than a quarter of its style at $\tau=0.2$ (\cref{fig:when}). $^\dagger$: the 95\% CI for the estimated increase in person leakage includes zero.}
\label{tab:models_route}
\end{table*}

\paragraph{The controls do not reach low leakage} (\cref{fig:frontier}).
A negative prompt against people barely helps ($+52.4\to+43.9$\pp under the artist suffix), and fine-tuning on stylized data helps more but not enough: $+29.7$\pp for LoRA and $+41.0$\pp for the unrouted register adapter.
The unrouted registers leak \emph{more} than LoRA at the same budget (their increase minus LoRA's, paired over prompts: $+11.3$ [$+7.9$, $+14.8$]\pp): registers \emph{next to} the image tokens add a channel but leave the old one open.
Routing them, which changes only what the image queries read, moves the leakage from $+41.0$ to $+3.4$\pp, and $\lambda$ moves it back.
Giving the model less \aux text is not routing either: blending the conditioning toward the content prompt, $E(c)+w\,(E(p)-E(c))$, stays on the mixing line ($w=0.5$: $+8.3$\pp with 15\% of the style, where temporal routing keeps 34\%) and fails on prefixes, whose positions do not align (GenEval $-13.5$ to $-15.1$), and down-weighting the attention to \aux tokens barely reduces leakage ($+43.0$\pp at weight 0.1), since the summary run still carries the auxiliary information responsible for leakage.

\paragraph{The three routes.}
Temporal and register routing reach the low-leakage regime that the controls do not.
Temporal routing with $\tau=0.4$ removes 84\% of the artist-induced leakage ($+8.3$ [$+6.1$, $+10.5$]\pp) and keeps 34\% of the style.
Register routing brings it to $+3.4$ [$+1.4$, $+5.6$]\pp with 25\% of the style, and its $\lambda$ sweep connects this point continuously to the unrouted regime ($+45.9$\pp at $\lambda=1$).
The two curves nearly coincide: at equal style, the learned route leaks up to 4\pp less on the suffixes, and on the prefix, where channel splices do not apply, the two are indistinguishable ($+31.9\to+5.7$\pp with 41\% of the style, and $+1.3$\pp with 26\%).
Both lie well below the line reachable by mixing full-prompt and clean-prompt images: at the style of temporal routing with $\tau=0.4$, that line leaks $+17.9$\pp instead of $+8.3$\pp.
As a second, image-based style measure, \emph{CSD retention} measures how far the image moves from the system's clean image toward the base model's full-prompt image in CSD style space~\cite{somepalli2024csd} (\suppref{sec:supp_csd}).
With it, the order is the same and the learned route's advantage grows: at $+12$\pp it keeps 38\% of the CSD style ($\lambda=0.25$) against about 30\% for temporal routing, and at $+3$--$4$\pp 22\% against 15\% (\suppref{sec:supp_csd}).
Channel routing lies on the mixing line on DreamShaper ($+24.5$\pp), because its summary run carries only half of the leakage (\cref{sec:channel}); on SDXL, where the summary run carries all of it, it matches temporal routing (\cref{sec:models}).
Part of the measured style is the leak itself (aux gain 18.5 with a leaked person vs.\ 11.8 without). On pairs where neither the base nor the routed image shows a person, temporal routing keeps 42\% of the style, register routing as much at the same leakage, and the embedding blend 18\%; on the style suffix, which barely leaks, temporal routing keeps 44\% (\suppref{sec:supp_confound}). Most of its style cost thus comes from style also being set early (\cref{sec:when}).
That a sampling schedule and a trained adapter land on the same curve, and that the channel swap joins it on SDXL, suggests, as a hypothesis (full curves exist for DreamShaper only), that the curve reflects how a model uses \aux text, not a limitation of one route: an artist name can influence appearance through the choice of subjects and objects that the model draws.

\paragraph{Cost and composition.}
Temporal routing with $\tau\ge0.4$ almost removes \aux-induced neglect (GenEval $-0.5$ to $-2.4$ points instead of $-6.0$ to $-11.0$), also on style and quality suffixes, and leaves clean prompts untouched.
The register adapter loses 4.9 points of clean-prompt GenEval relative to the base, more than the LoRA trained on the same data ($-2.9$), and its \aux-induced loss ($-4.0$ to $-5.9$) is not significantly larger than LoRA's.
Routing also composes with fine-tuning, which can move the curve: on the LoRA, temporal routing with $\tau=0.2$ brings the artist-induced increase from $+29.7$ to $+9.0$ [$+6.6$, $+11.3$]\pp at an aux gain of 7.0 [6.7, 7.4], more than the base model keeps at the same leakage (5.4 at $\tau=0.4$), and it removes the \aux-induced GenEval loss ($-0.4$ instead of $-6.0$; dotted in \cref{fig:frontier}).

\subsection{Training-free routing across models}
\label{sec:models}

\cref{tab:models_route} applies the two training-free routes to all six models.
Temporal routing reduces the leakage in every model, for suffixes and for prefixes, and adds no GenEval loss: under the artist suffix the change relative to the clean prompt is $-2.5$ to $+2.4$ points, against $-1.4$ to $-9.8$ without routing.
On SDXL, $\tau=0.2$ brings the artist-induced increase from $+41.0$ to $+10.1$ [$+7.1$, $+13.2$]\pp with 52\% of the style; $\tau=0.4$ matches channel routing ($+2.2$ vs.\ $+3.1$\pp, both keeping about a quarter of the style).
Like the channel swap, the embedding blend does better here than on DreamShaper ($w=0.75$: $+13.4$\pp with 60\% of the style), but at low leakage it keeps less ($w=0.5$: $+1.3$\pp with 11\%, $\tau=0.4$: 26\%), loses 4--5 GenEval points and fails on prefixes (\suppref{sec:supp_confound}).
Where style is fixed early (\cref{sec:when}), $\tau$ must be small and less style is kept: on Z-Image, $\tau=0.125$ (the first of 8 steps) brings $+42.5$ to $+13.0$\pp with 37\% of the style, and the prefix $+16.3$ to $+2.9$\pp with 42\%, where isolating the \aux tokens keeps none.
On SD3.5, the first 10\% of the steps suffice: $+10.8\to+4.0$\pp with 59\% of the style. On FLUX, the same split brings $+14.3$ to $+4.2$\pp (41\% of the style) and the prefix $+13.2$ to $+1.8$\pp, where it also removes the neglect (GenEval $-8.1\to+0.2$); for suffixes, swapping the pooled vector is the better route there ($+1.3$\pp, keeping 35\% of the style).

\paragraph{Single names and real prompts.}
For a single pool entry (\textsf{A}\texttt{\_suf5}), temporal routing brings the increase from $+7.8$ to $+1.4$\pp on SDXL ($\tau=0.2$, 46\% of the style) and from $+6.0$ to $+1.6$\pp on Z-Image ($\tau=0.125$, 36\%), both within noise of zero.
On 662 DiffusionDB prompts with artist names and no person word in their content (\suppref{sec:supp_real}), the full prompt raises the person rate over its content part by $+8.2$\pp (DreamShaper) and $+9.7$\pp (SDXL), and by $+2.1$ to $+7.7$\pp in the other four models; in the first two, 29\% and 26\% of the images show a person that the content-only image lacks (10\% in DreamShaper when only the seed changes).
Temporal routing ($\tau=0.4$) brings this to 23\% and 21\% with the lexicon split (in-sample here), which misses 42\% of real \aux spans, and to 16\% and 11\% with an LLM split (55\% and 43\% of the style); in the other four, the LLM split brings it from 16--27\% to 10--15\% (36--61\% of the style), the lexicon split by only 2.5--4 points, so on real prompts the quality of the content/auxiliary split, more than the choice of route, limits the gain.

\section{Conclusion}
\label{sec:conclusion}

We examine how auxiliary text intended to control appearance introduces unrequested content in text-to-image generation.
\bench measures leakage and neglect across six models, while conditioning interventions identify the pathways and denoising stages responsible.
Leakage shares pathways with the desired style, but their timing is partially separable.
These findings motivate channel, temporal and register routing, which improve the leakage--style trade-off by restricting auxiliary access to content formation.
Training-free routing reduces leakage across the evaluated models, and matched adapter controls on DreamShaper isolate the benefit of restricting the read path.
These results motivate evaluating scene preservation under appearance instructions and designing conditioning architectures with distinct controls for content and appearance.

\noindent\textit{Limitations and future work.}
Our evaluation covers COCO-detectable entities with a detector that may score stylized images lower, measures style with automatic proxies rather than human judgments, and uses an artist pool weighted toward figurative painters.
Register routing is tested on one SD1.5 backbone, and all routes require a content/auxiliary split.
Broader evaluation, better prompt decomposition and other backbones may reduce the remaining style cost.

\section*{LLM Usage Statement}
An LLM (Qwen3.8-27B) is part of our measurement pipeline: it tagged the prompt spans used for the token statistics and the lexicon (\cref{sec:e0}, validated against 499 human-labelled prompts) and provided the LLM split in the real-prompt experiment (\cref{sec:models}). A vision--language model (Qwen3-VL-8B) serves as a second person judge to check the leakage metric (\cref{sec:setup}).
LLM-based assistants were used to write and debug experiment code, to search for related work, and to polish the text.
The authors take full responsibility for all content.

{
    \small
    \bibliographystyle{ieeenat_fullname}
    \bibliography{main}
}

\clearpage
\edef\arxivpage{\the\value{page}}
\def\maketitlesupplementary{%
  \setcounter{page}{\arxivpage}%
  \twocolumn[\centering\Large\textbf{Appendix}\par\vspace{1.0em}]}
\appendix
\clearpage
\setcounter{page}{1}
\maketitlesupplementary

\section{\bench details}
\label{sec:supp_bench}
\paragraph{Fragment pools.}
Each of \Q, \Sty and \A has a curated pool of 30 frequent phrases; the pools overlap strongly with the most frequent LLM-tagged chunks in DiffusionDB (\cref{sec:e0}).
The \A pool also contains platform tags (``artstation'', ``pixiv'', ``deviantart'', ``cgsociety'', ``behance'').
A fragment is built by drawing distinct phrases and joining them with ``, '' until the next phrase would exceed the target CLIP length. The joining commas are labelled \F.
For mixed fragments, the category of each phrase is drawn uniformly from \Q/\Sty/\A.
\F fragments are drawn from separators such as ``,'', ``;'', ``, and'', ``, with'', ``, the'' and ``, of''.
The random generator is keyed by (prompt, category, dose), so \texttt{M\_pre20} uses exactly the same fragment as \texttt{M\_suf20}.
\paragraph{Pools.} {\footnotesize
\Q: masterpiece; best quality; highly detailed; 8k; ultra realistic; sharp focus; award winning; high resolution; intricate details; 4k; hyper detailed; ultra hd; high quality; extremely detailed; photorealistic; detailed; hdr; uhd; professional; trending on artstation; stunning; beautiful; perfect composition; insanely detailed; absurdres; elegant; epic; highly detailed textures; crisp; rich details.\par
\Sty: oil painting; cinematic lighting; digital art; concept art; volumetric lighting; octane render; unreal engine 5; bokeh; matte painting; studio lighting; dramatic lighting; soft lighting; depth of field; golden hour; illustration; digital painting; watercolor; 35mm film; rim light; fantasy; vibrant colors; moody atmosphere; ray tracing; cinematic; anime style; photography; sci-fi; dark fantasy; pastel colors; smooth gradients.\par
\A: by greg rutkowski; by alphonse mucha; by artgerm; by wlop; by makoto shinkai; by james jean; by ross tran; by stanley artgerm lau; by beeple; by craig mullins; by thomas kinkade; by studio ghibli; by ilya kuvshinov; by rossdraws; by peter mohrbacher; by simon stalenhag; by moebius; by hayao miyazaki; by krenz cushart; by loish; by zdzislaw beksinski; by ruan jia; by tom bagshaw; by magali villeneuve; by john singer sargent; artstation; pixiv; deviantart; cgsociety; behance.\par
\F: \texttt{,}\ \texttt{.}\ \texttt{;}\ and \texttt{,} followed by and, with, the, of, in, a, for, to, as.}
Phrases are drawn without replacement within a fragment. ``trending on artstation'' is in the \Q pool, as in the tagged data, and ``artstation'' in the \A pool.

\begin{table}[h]
\centering\footnotesize
\begin{tabular}{@{}lccc|lccc@{}}
\toprule
Cond. & mean & min & max & Cond. & mean & min & max \\
\midrule
\texttt{clean} & 7.7 & 5 & 12 & \texttt{F\_suf20} & 29.2 & 26 & 34 \\
\texttt{Q\_suf20} & 27.8 & 22 & 33 & \texttt{M\_suf10} & 17.1 & 9 & 23 \\
\texttt{S\_suf20} & 27.5 & 22 & 33 & \texttt{M\_suf20} & 27.1 & 19 & 33 \\
\texttt{A\_suf20} & 26.5 & 18 & 33 & \texttt{M\_suf40} & 47.2 & 39 & 53 \\
 & & & & \texttt{M\_pre20} & 27.1 & 19 & 33 \\
\bottomrule
\end{tabular}
\caption{Prompt length in CLIP tokens (without special tokens) per condition, over the 553 prompts. No prompt exceeds the 77-token CLIP window.}
\label{tab:lengths}
\end{table}

\paragraph{The 10-token mixed suffix.}
\texttt{M\_suf10} holds one or two phrases. It raises person leakage by $+13.4$\pp in DreamShaper, $+2.4$\pp in SDXL and PixArt-$\Sigma$, $+1.6$\pp in Z-Image and $+0.5$\pp in SD3.5 and FLUX, and changes GenEval by $-1.3$ to $-4.5$ points.

\paragraph{Samplers.}
All models use their default sampler and settings in \texttt{diffusers}: DreamShaper (512$^2$, 25 steps, CFG 7.5) and SDXL (1024$^2$, 30 steps, CFG 7.0) with DPM-Solver++~\cite{lu2025dpmsolverpp} (multistep); PixArt-$\Sigma$ (1024$^2$, 20 steps, CFG 4.5) with its default DPM-Solver; SD3.5-Medium (1024$^2$, 28 steps, CFG 4.5) and FLUX.1-dev (1024$^2$, 28 steps, distilled guidance 3.5) with flow-matching~\cite{lipman2023flow,liu2023rectified} Euler; Z-Image-Turbo (1024$^2$, 9 scheduler steps, i.e.\ 8 transformer calls, no CFG) with flow-matching Euler.
DreamShaper, SDXL and PixArt-$\Sigma$ run in fp16, the others in bf16.
Temporal schedules count denoiser calls: the content prompt conditions the first $\mathrm{round}(\tau N)$ of the $N$ calls (\eg 3 of 28 for $\tau=0.1$ in SD3.5 and FLUX, 1 of 8 for $\tau=0.125$ in Z-Image); the unconditional prompt is empty throughout, except for the negative-prompt control.

\paragraph{Evaluation.}
We use the official GenEval detector (Mask2Former~\cite{cheng2022mask2former}, mmdet3) and thresholds.
Our re-implementation reproduces the per-image outcomes of the official script.
SD1.5 obtains 0.425 overall, against 0.43 reported in the GenEval paper.
Leakage counts every detected COCO class that the prompt does not request, at the GenEval confidence threshold.
CIs are bootstrapped over prompts, with the seeds of a prompt resampled together.
Resampling the seeds as well (two-stage bootstrap) widens the DreamShaper CIs by 1--30\% (\eg temporal routing $\tau=0.4$, artist suffix: $[+6.2, +10.5]$ becomes $[+5.8, +10.9]$\pp) and moves no interval across zero.

\paragraph{A second person judge.}
Because the detector is trained on photographs, we re-score person presence with a vision--language model, Qwen3-VL-8B-Instruct~\cite{bai2025qwen3vl}, asked whether the image shows ``a person or a human figure, in any style (photo, painting, drawing, statue), including a partly visible face or body'' (yes if $p(\text{yes})>0.5$).
We judge 16.6k images: clean, artist-suffix and mixed-prefix images of DreamShaper (2 seeds), SDXL and Z-Image-Turbo, and their routed and control versions.
On the stylized artist-suffix images, the two judges agree on 94.9\%, 93.2\% and 94.1\% of the images (Cohen's $\kappa=0.89$, $0.86$, $0.88$).
Disagreements are mostly borderline: animals dressed as people, figures on book covers or labels, tiny distant pedestrians.
\cref{tab:vlm} recomputes the leakage with the second judge; every number stays within its CI or within 4\pp of the detector's, and the ordering of all systems is unchanged.

\begin{table}[h]
\centering\footnotesize
\setlength{\tabcolsep}{4pt}
\begin{tabular}{@{}llcc@{}}
\toprule
Model & System, condition & detector & Qwen3-VL \\
\midrule
DreamShaper & base, \textsf{A}\texttt{\_suf20} & $+52.4$ & $+52.1$ \\
 & base, \texttt{M\_pre20} & $+31.9$ & $+32.4$ \\
 & negative prompt, \textsf{A} & $+43.9$ & $+44.0$ \\
 & temporal $\tau=0.4$, \textsf{A} & $+8.3$ & $+7.9$ \\
 & temporal $\tau=0.4$, \texttt{M\_pre20} & $+5.7$ & $+3.8$ \\
 & register $\lambda=0$, \textsf{A} & $+3.4$ & $+3.1$ \\
 & register $\lambda=0$, \texttt{M\_pre20} & $+1.3$ & $+1.0$ \\
\midrule
SDXL & base, \textsf{A}\texttt{\_suf20} & $+41.0$ & $+41.8$ \\
 & base, \texttt{M\_pre20} & $+16.6$ & $+16.1$ \\
 & temporal $\tau=0.2$, \textsf{A} & $+10.1$ & $+11.2$ \\
 & temporal $\tau=0.2$, \texttt{M\_pre20} & $+3.6$ & $+4.0$ \\
 & temporal $\tau=0.4$, \textsf{A} & $+2.2$ & $+5.1$ \\
\midrule
Z-Image-Turbo & base, \textsf{A}\texttt{\_suf20} & $+42.5$ & $+46.1$ \\
 & base, \texttt{M\_pre20} & $+16.3$ & $+18.4$ \\
 & temporal $\tau=0.125$, \textsf{A} & $+13.0$ & $+11.4$ \\
 & temporal $\tau=0.125$, \texttt{M\_pre20} & $+2.9$ & $+3.4$ \\
\bottomrule
\end{tabular}
\caption{Person leakage (pp, paired increase over the clean image) measured with the GenEval detector and with a VLM judge on the same images. Typical 95\% CIs are $\pm2$--$4$\pp.}
\label{tab:vlm}
\end{table}

\paragraph{A second judge for neglect.}
We also re-score GenEval correctness with the same VLM, asking one yes/no question per image built from the GenEval metadata (\eg ``Does the image show exactly two dogs (not more, not fewer)?'', ``Is the bench to the left of the bird?'').
On clean images it agrees with the detector on 82\%, 80\% and 85\% of the images of DreamShaper, SDXL and Z-Image-Turbo ($\kappa=0.65$, $0.59$, $0.51$); it is more lenient on attribute binding and position.
It confirms part of the neglect, at about half the detector's size: under the mixed prefix GenEval drops by $8.3$ [$4.7$, $11.6$] points on DreamShaper and $4.3$ [$0.9$, $8.0$] on SDXL (detector: $11.0$ and $8.7$), under the artist suffix by $5.1$ [$1.5$, $8.8$] on DreamShaper, under the style suffix by $4.2$ [$0.9$, $7.2$] on DreamShaper and under the quality suffix by $3.8$ [$0.2$, $7.4$] on SDXL.
The drops that the detector finds under the mixed suffix, the quality suffix on DreamShaper and the style and artist suffixes on SDXL are not significant with the VLM, so part of the detector's neglect comes from the style shift itself; on Z-Image-Turbo neither judge finds significant neglect.
With temporal routing every VLM change lies between $-1.8$ and $+2.5$ points and none is significantly negative (DreamShaper $\tau=0.2/0.4$, SDXL $\tau=0.2/0.4$, Z-Image-Turbo $\tau=0.125/0.25$), so by this judge routing recovers all of the neglect.

\section{Interventions: implementation and checks}
\paragraph{Per-architecture layouts.}
\begin{itemize}
\item Cross-attention models (UNet, PixArt): image queries read the text keys.
\item SD3.5 (MMDiT): joint attention over $[\text{image};\ \text{CLIP 77}\oplus\text{T5 256}]$.
\item FLUX: text-first joint attention in the double-stream blocks, followed by single-stream blocks.
\item Z-Image: single-stream attention over $[\text{image};\ \text{caption}]$. The caption is padded with a learned \texttt{cap\_pad\_token} to a multiple of 32. There are two text-only context-refiner layers and two image-only noise-refiner layers.
\end{itemize}
For Z-Image, the Qwen3 chat-template prefix is labelled \texttt{bos}, the suffix \texttt{<|im\_end|>\textbackslash n<|im\_start|>assistant\textbackslash n} is labelled \texttt{eos}, and the learned padding is labelled \texttt{pad}.

\paragraph{Exactness.}
\begin{itemize}
\item Key masks gather keys instead of adding $-\infty$ biases.
\item Z-Image is run at batch size 1, so that no batch padding enters the masks.
\item Our Z-Image processor is bitwise identical to the stock processor when run as a single attention call. Run as split image/text calls, it differs by 1.3\% relative, which is less than the model's own bf16-vs-fp32 difference (1.5\%).
\item The isolate unit test is described in \cref{sec:interventions}.
\end{itemize}

\paragraph{Splice positions.}
The \texttt{sum} splice copies the clean prompt's run of \texttt{eos}/\texttt{pad} tokens, starting at its \texttt{eos}, into the full prompt's run, separately for each encoder segment.
This keeps the clean \texttt{eos} itself.
The \texttt{core} splice replaces content positions with their clean-prompt encodings.
Because CLIP and Qwen3 are causal, the \texttt{core} splice is a no-op for suffixes on those encoders, and we verify that this is exactly the case.

\section{Additional tracing results}
\label{sec:supp_trace}

\paragraph{Pilot channel map.}
\cref{tab:channels_pilot} applies every intervention to every model on 80 single-object prompts.
In SDXL and SD3.5, masking the \aux tokens barely changes leakage, while swapping the summary run removes it.
In Z-Image, the key mask leaves leakage at 19.4\% (clean 14.4\%), and only isolate, which also hides \aux tokens from the other text tokens in the single-stream blocks and the text refiner, brings it to 13.8\%.
Z-Image's chat-template suffix plays the role of an LLM summary, but swapping it has little effect (21.9\%).

\begin{table*}[h]
\centering\small
\setlength{\tabcolsep}{4pt}
\resizebox{\textwidth}{!}{\begin{tabular}{@{}llcccccc@{}}
\toprule
Model & Encoder & clean & none & key mask \aux & isolate \aux & swap \texttt{sum} & all paths cut \\
\midrule
DreamShaper & CLIP-L & 15.0 & 40.6 / 12.9 & 35.0 / 11.0 & -- & 31.2 / 7.9 & 16.3 / 0.1 \\
SDXL & CLIP-L+G, pooled & 10.0 & 26.9 / 13.7 & 23.7 / 13.0 & -- & \textbf{11.3 / 6.2} & \phantom{0}7.5 / $-0.1$ \\
SD3.5-M & CLIP-L/G+T5, pooled & \phantom{0}9.4 & 14.4 / 10.0 & 13.8 / \phantom{0}8.5 & 14.4 / 4.8 & \textbf{\phantom{0}8.7 / 7.0} & \phantom{0}6.2 / 0.3 \\
PixArt-$\Sigma$ & T5 & \phantom{0}4.4 & 11.9 / \phantom{0}8.8 & \textbf{\phantom{0}6.2 / 0.5} & -- & 11.9 / 8.8 & -- \\
FLUX.1-dev & T5, pooled CLIP & 15.0 & 25.0 / \phantom{0}8.5 & 18.8 / \phantom{0}5.3 & 16.3 / 3.6 & 20.6 / 8.4 & 17.5 / 0.0 \\
Z-Image-Turbo & Qwen3-4B & 14.4 & 25.6 / \phantom{0}7.2 & 19.4 / \phantom{0}1.3 & \textbf{13.8 / 0.0} & 21.9 / 7.2 & 17.5 / $-0.1$ \\
\bottomrule
\end{tabular}}
\caption{Channel map. Mixed 20-token suffix; each cell is person leakage (\%) / aux gain ($\times100$). The ``clean'' column gives the clean-prompt leakage. Bold marks the smallest cut that returns leakage to the clean level. ``All paths cut'' combines the token cut with the \texttt{sum} and \texttt{pool} splices; it is the positive control. On FLUX, swapping only the pooled vector gives 13.8 / 5.0, and on SDXL and SD3.5 it gives 25.0 / 12.8 and 16.3 / 8.6. Pilot scale: 80 single-object prompts $\times$ 2 seeds, person CI $\approx\pm7$\pp; \cref{tab:channels} in the main paper confirms the key cells on the full \bench.}
\label{tab:channels_pilot}
\end{table*}

\paragraph{Depth.}
\begin{table}[h]
\centering\small
\setlength{\tabcolsep}{4pt}
\begin{tabular}{@{}lcc@{}}
\toprule
\aux text visible in & \textsf{A}\texttt{\_suf20} & \texttt{M\_pre20} \\
\midrule
all blocks (base) & $+52.5$ / 16.1 & $+32.5$ / 13.9 \\
\texttt{down0} only & $-2.5$ / $-0.1$ & $+0.0$ / 0.5 \\
\texttt{down1} only & $+2.5$ / $-0.0$ & $+3.8$ / 0.4 \\
\texttt{down2} only & $+12.5$ / 5.6 & $+8.8$ / 6.3 \\
\texttt{mid} only & $+6.2$ / 1.3 & $+5.0$ / 0.7 \\
\texttt{up1} only & $+8.8$ / 4.3 & $+6.2$ / 4.7 \\
\texttt{up2} only & $+3.8$ / 0.5 & $+2.5$ / 1.2 \\
\texttt{up3} only & $+0.0$ / $-0.1$ & $+0.0$ / 0.3 \\
decoder (\texttt{up1--3}) only & $+6.2$ / 5.7 & $+5.0$ / 5.8 \\
encoder + mid only & $+43.8$ / 9.8 & $+30.0$ / 8.0 \\
\midrule
last 60\% of steps ($\tau=0.4$) & $+6.2$ / 6.1 & $+6.2$ / 6.0 \\
first 20\% of steps only & $+16.2$ / 2.1 & $+13.8$ / 3.2 \\
first 40\% of steps only & $+42.5$ / 7.2 & $+22.5$ / 7.2 \\
\bottomrule
\end{tabular}
\caption{Depth and time (DreamShaper, 80 prompts, seed 0). Each cell: increase in person leakage over the clean prompt (pp) / aux gain ($\times100$). In all other blocks or steps the denoiser is conditioned on the content prompt. Blocks are the UNet attention blocks from high (\texttt{down0}, \texttt{up3}) to low resolution. Person CIs are about $\pm8$\pp.}
\label{tab:depth}
\end{table}
\cref{tab:depth} restricts \aux text by depth. With \aux text visible only in one of the high- or mid-resolution blocks (\texttt{down0}, \texttt{down1}, \texttt{up2}, \texttt{up3}), neither leakage nor style changes measurably.
Visible only in \texttt{down2}, it causes $+12.5$\pp leakage with aux gain 5.6; only in \texttt{up1}, the lowest-resolution up block with attention, $+8.8$\pp with 4.3.
Leakage and style thus enter through the same low-resolution blocks; the middle block alone contributes little ($+6.2$\pp, 1.3). Shown to the decoder only, \aux text gives $+6.2$\pp with aux gain 5.7, close to temporal routing with $\tau=0.4$; shown to the encoder and middle block only, it gives $+43.8$\pp with 9.8. Restricting \aux text by depth thus moves along the same trade-off as restricting it by time.

\begin{figure}[h]
\centering
\includegraphics[width=\linewidth]{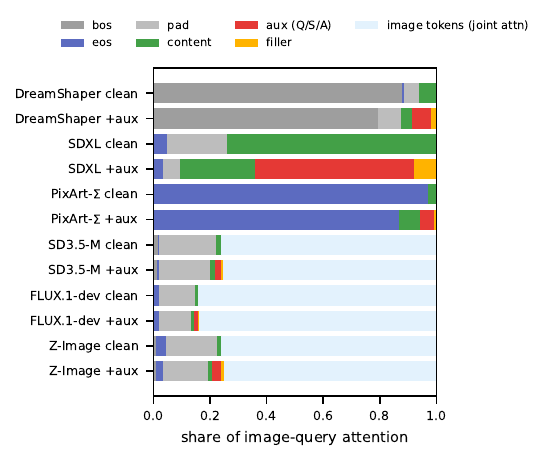}
\caption{Attention mass of image queries per token class, averaged over layers and steps (80 prompts, clean vs.\ \texttt{M\_suf20}). In joint-attention models the remainder goes to image tokens.}
\label{fig:mass}
\end{figure}

\paragraph{Attention mass.}
\cref{fig:mass} shows where the image queries' attention goes in each model. Image queries spend little of their attention on prompt content: in DreamShaper, 88\% of the cross-attention mass goes to the \texttt{bos} sink; in PixArt-$\Sigma$, 97\% goes to the T5 \texttt{</s>}. In the joint-attention models, 76--84\% of each image query's mass stays on image tokens, and most of the text share goes to tokens that carry no prompt information: padding in SD3.5 and FLUX and Z-Image's \emph{learned} caption padding. These models have thus learned their own registers, as reported for template tokens in other DiTs~\cite{li2026template}, but \aux text is not confined to them; register routing confines it.

\paragraph{Neglect is mostly competition.}
On the pilot (80 single-object prompts $\times$ 4 seeds, DreamShaper), the key mask, which removes both the attention mass and the content of the \aux tokens, reduces the GenEval loss from $-4.7$ to $-1.9$ for \Q and from $-5.6$ to $-2.8$ for \Sty.
Zeroing their values keeps the attention mass and removes only the content; it recovers much less ($-3.8$ and $-4.7$).
\aux tokens thus mainly dilute the attention that content tokens receive; with an \aux suffix, the share of image-query attention on content tokens falls from 6.1\% to 3.8\%.

\paragraph{Leakage and neglect dissociate.}
Under the artist suffix, the probability of a leaked person and the GenEval change on images with and without one are: DreamShaper 62.9\%, $-13.4$, $-3.7$; SDXL 49.2\%, $-9.2$, $-3.9$; SD3.5 17.9\%, $0.0$, $-3.5$; PixArt-$\Sigma$ 9.9\%, $0.0$, $-5.4$; FLUX 21.3\%, $-0.9$, $-2.5$; Z-Image 50.1\%, $-1.4$, $-1.4$. (In SD3.5 and PixArt-$\Sigma$, the gains and losses on images with a leaked person cancel exactly.)

\section{Register adapter: details and variants}
\label{sec:supp_train}
\begin{itemize}
\item \textbf{Data and recipe.} 2.08M MidJourney-v5 image--caption pairs; TagErase (each comma-separated caption chunk is dropped with probability $p=0.15$); $\sim\!512^2$ aspect buckets; MinSNR-weighted~\cite{hang2023minsnr} ($\gamma=5$) Charbonnier loss (a smooth $L_1$, $\sqrt{x^2+\epsilon^2}$) on $\hat x_0$ computed from the $\epsilon$-prediction; AdamW, learning rate $10^{-4}$, weight decay 0.01; 10k steps at batch size 64 on H200 GPUs, with identical data order for all variants.
\item \textbf{LoRA.} Rank 59 on $q,k,v,o$ of all self- and cross-attention layers, matched to the 11.8M parameters of the register adapter.
\item \textbf{Routing split.} The content prompt is the lexicon split for training captions and test prompts. The lexicon has precision 0.995 and recall 0.58 against the LLM tagger on DiffusionDB; it recovers all \A and \Sty fragments of \bench and leaves some quality phrases and all filler in the content prompt. Using \bench's exact spans instead changes the pilot results by at most 1.2\pp.
\item \textbf{Other register variants} (pilot, 80 prompts $\times$ 4 seeds). Timestep-conditioned LayerNorm on the registers is worse than LoRA on mixed suffixes (leakage DiD $+6.9$ [$+1.2$, $+12.2$]\pp); independent per-block registers without carrying do not reduce leakage at all (DiD vs.\ base $+0.0$ [$-8.1$, $+9.1$]\pp); 16 learned key/value sinks per cross-attention layer reduce clean-prompt GenEval by 8.1 points without changing leakage significantly. A longer, 200k-step run of the unrouted adapter still leaks more than the 10k-step LoRA ($+34.5$ vs.\ $+29.7$\pp under the artist suffix).
\item \textbf{Full-bench DiDs} of the routed adapter vs.\ LoRA: $-26.2$ [$-30.4$, $-22.2$]\pp (artist suffix), $-12.9$ [$-16.3$, $-9.3$] (\texttt{M\_suf20}), $-22.3$ [$-25.9$, $-18.8$] (\texttt{M\_suf40}), $-18.2$ [$-21.9$, $-14.5$] (\texttt{M\_pre20}). Its \aux-induced GenEval loss is never significantly larger than LoRA's.
\end{itemize}

\section{Second style measure and preference score}
\label{sec:supp_csd}
\cref{tab:csd} repeats the DreamShaper comparison of \cref{fig:frontier} with CSD retention (\cref{sec:frontier}), $[\cos(m,f)-\cos(c,f)]/[1-\cos(c,f)]$ for the CSD embeddings $m$, $c$ and $f$ of the image, the system's clean image and the base model's full-prompt image, averaged as a ratio of means, and with the change in PickScore~\cite{kirstain2023pick} relative to the base model's full-prompt image, both scored against the full prompt.
CSD retention compares every system with the \emph{base} model's look, so it also counts the change in look caused by fine-tuning: LoRA and the unrouted adapter keep only 50--58\% even though they do not route.
The order of the routes is the same as with the aux gain, and at equal leakage the learned route keeps more CSD style than temporal routing.
Comparing the register route with temporal routing interpolated to the same leakage (bootstrap over prompts), the difference in CSD retention is $+9.2$ [$+1.2$, $+17.4$] points at $\lambda=0$ and $+8.0$ [$+3.6$, $+12.1$] at $\lambda=0.25$ under the artist suffix; under the mixed suffix and prefix it is $+3$ to $+8$ points but not significant, and at $\lambda=0.75$ the register route keeps less ($-14$ to $-17$).
The advantage is thus reliable only for the artist suffix at low leakage.
PickScore against the full prompt rewards the requested style, so it falls with every route, as style does; fine-tuning on MidJourney data also lowers it on clean prompts ($-0.41$ for LoRA, $-0.62$ for the register adapters), which accounts for part of the adapters' gap.
On SDXL the two style measures agree on the training-free routes: under the artist suffix, temporal routing keeps 41\% of the CSD style at $\tau=0.2$ and 19\% at $\tau=0.4$ (52\% and 26\% of the aux gain), the summary swap 29\% (28\%), and the negative prompt 84\% (98\%).

\begin{table}[h]
\centering\scriptsize
\setlength{\tabcolsep}{2.5pt}
\begin{tabular}{l rrrr rrrr}
\toprule
 & \multicolumn{4}{c}{artist suffix} & \multicolumn{4}{c}{mixed prefix} \\
\cmidrule(lr){2-5}\cmidrule(lr){6-9}
System & $\Delta$pers. & aux & CSD\% & $\Delta$Pick & $\Delta$pers. & aux & CSD\% & $\Delta$Pick \\
\midrule
Base & $+52.4$ & 15.9 & 100 & $+0.00$ & $+31.9$ & 13.2 & 100 & $+0.00$ \\
Content prompt only & $+1.0$ & 0.0 & 0 & $-1.13$ & \multicolumn{4}{c}{--} \\
Negative prompt & $+43.9$ & 14.8 & 78 & $0.00$ & $+26.5$ & 12.4 & 75 & $-0.03$ \\
LoRA & $+29.7$ & 13.4 & 55 & $-0.42$ & $+19.4$ & 10.9 & 50 & $-0.40$ \\
Unrouted registers & $+41.0$ & 14.3 & 58 & $-0.56$ & $+21.9$ & 11.2 & 50 & $-0.59$ \\
\midrule
Channel: swap \texttt{sum} & $+24.5$ & 7.8 & 44 & $-0.70$ & \multicolumn{4}{c}{--} \\
\midrule
Temporal, $\tau=0.2$ & $+24.5$ & 10.0 & 46 & $-0.47$ & $+13.0$ & 8.6 & 43 & $-0.44$ \\
Temporal, $\tau=0.4$ & $+8.3$ & 5.4 & 26 & $-0.84$ & $+5.7$ & 5.3 & 26 & $-0.81$ \\
Temporal, $\tau=0.6$ & $+4.2$ & 3.1 & 15 & $-1.00$ & $+1.6$ & 3.4 & 15 & $-1.00$ \\
\midrule
Register, $\lambda=0.5$ & $+23.8$ & 11.1 & 50 & $-0.73$ & $+14.2$ & 8.8 & 45 & $-0.69$ \\
Register, $\lambda=0.25$ & $+11.9$ & 7.6 & 38 & $-1.10$ & $+6.9$ & 6.1 & 33 & $-0.98$ \\
Register, $\lambda=0$ & $+3.4$ & 4.0 & 22 & $-1.46$ & $+1.3$ & 3.4 & 19 & $-1.34$ \\
\bottomrule
\end{tabular}
\caption{\textbf{Two style measures and PickScore} on DreamShaper (full \bench, 553 prompts $\times$ 2 seeds). $\Delta$pers.: person leakage increase (pp); aux: aux gain ($\times100$); CSD\%: CSD retention; $\Delta$Pick: PickScore change vs.\ the base model's full-prompt image. 95\% CIs are $\pm1$--$2$ points for CSD\% and $\pm0.07$ for $\Delta$Pick.}
\label{tab:csd}
\end{table}

\section{Style measure and leaked content; per-artist leakage}
\label{sec:supp_confound}
\paragraph{Does the aux gain count the leaked person?}
The aux gain compares the image with the text of the \aux fragment, and the text of an artist fragment also describes what the artists paint.
\cref{tab:confound} splits the pairs by whether the base model's full-prompt image shows an unrequested person (pairs whose clean image shows one are excluded).
The base model's aux gain is a third to four fifths higher when it draws the person, so part of the measured style is the leak itself.
On the pairs where neither the base nor the routed image shows a person, routes keep more of the style than on average: temporal routing keeps 42--46\% on DreamShaper ($\tau=0.4$) and 60--63\% on SDXL ($\tau=0.2$), against 34--41\% and 52--62\% on all pairs; the register route keeps 28--36\% against 25--31\%, and on Z-Image the share does not change. Routing therefore costs style even where no person is involved, but less than the main tables suggest.

\paragraph{The trade-off on leak-free pairs.}
To compare routes without this confound, we measure, for every DreamShaper system, the style kept only on the pairs where neither the base nor the system's image shows an unrequested person (artist suffix; mixed suffix and prefix in parentheses).
Temporal routing with $\tau=0.2/0.4/0.6$ keeps 69/42/25\% (71/46/31, 69/45/30) at a leakage of $+24.5/+8.3/+4.2$\pp; register routing with $\lambda=0.5/0.25/0$ keeps 73/54/28\% (78/56/36, 71/51/30) at $+23.8/+11.9/+3.4$\pp.
At equal leakage the two still coincide (at $+8.3$\pp, 42\% and, interpolated, 43\%).
The embedding blend with $w=0.75/0.5/0.25$ keeps 50/18/4\% (54/25/9, 74/47/17) at $+23.3/+8.3/+3.3$\pp, and down-weighting the attention to \aux tokens to 0.3/0.1 keeps 93/87\% at $+45.4/+43.0$\pp.
Routing, not a lower dose of \aux text, gives the better trade-off also where no person is drawn.

\paragraph{Dose baselines on SDXL.}
Under the artist suffix, the embedding blend with $w=0.75/0.5/0.25$ gives $+13.4/+1.3/+0.0$\pp at an aux gain of 9.6/1.7/0.3 (base 15.9), and down-weighting the attention to \aux tokens to 0.3/0.1 gives $+37.8/+38.5$\pp, against $+10.1$ and $+2.2$\pp at 8.3 and 4.1 for temporal routing with $\tau=0.2/0.4$.
On leak-free pairs, the blend keeps 63/12/2\% of the style and temporal routing 60/30\%, so the blend matches temporal routing at high style and keeps less at low leakage.
The blend also loses GenEval points on suffixes ($-4.2$ and $-4.7$ at $w=0.75/0.5$, against $-0.2$ and $0.0$ for temporal routing), and on the mixed prefix, whose positions do not align with the content prompt, it breaks prompt following ($-14.5$/$-21.2$; DreamShaper $-13.5$/$-15.1$).
That the blend works on SDXL but not on DreamShaper matches the channel map: in SDXL the summary run, which the blend dilutes, carries the leakage, as it also lets the channel swap match temporal routing there.

\paragraph{A guidance-space dose.}
A dose can also be applied to the guidance instead of the text: we use classifier-free guidance on the content prompt and add a fraction $f$ of the auxiliary direction, $\epsilon_\varnothing + w(\epsilon_c-\epsilon_\varnothing) + f\,w(\epsilon_p-\epsilon_c)$ at every step, where $\epsilon_p$, $\epsilon_c$ and $\epsilon_\varnothing$ are the predictions for the full prompt, the content prompt and the empty prompt and $w$ is the default guidance scale ($f=1$ is the base model, $f=0$ the content prompt).
On DreamShaper under the artist suffix, $f=0.75/0.5/0.25$ gives $+41.0/+21.1/+5.1$\pp at an aux gain of 13.1/8.0/2.6.
At the same leakage the random mix of full and clean prompt reaches 12.4/6.4/1.5 and temporal routing (interpolated) 13.5/9.0/3.6; under the mixed suffix and prefix the dose reaches 9.8/6.5/2.7 and 10.9/7.2/2.9 against 10.3/7.7/5.1 and 11.5/8.6/4.6 for temporal routing.
On leak-free pairs it keeps 80/53/20\% of the style under the artist suffix, against 63\% and 29\% for temporal routing at the leakage of $f=0.5$ and $0.25$.
Unlike the embedding blend it preserves prompt following, also under the mixed prefix (GenEval $-4.1/-1.5/-1.1$, temporal routing $-4.3/-2.4$ at $\tau=0.2/0.4$).
The guidance-space dose is therefore the strongest dose baseline, above the mixing line, but at equal leakage it keeps less style than temporal routing, by 0.4--2.4 aux-gain points (1.0--2.4 for $f\le0.5$): when the \aux text acts matters beyond how strongly it acts.

\paragraph{Style and quality suffixes.}
These suffixes barely leak (\cref{tab:phenomenon}), so they show what temporal routing costs without any leaked content.
On the style suffix it keeps 67\% and 44\% of the aux gain on DreamShaper ($\tau=0.2$, $0.4$) and 63\% and 38\% on SDXL, close to what it keeps on leak-free artist pairs (\cref{tab:confound}); on the quality suffix it keeps 76\% and 58\% (DreamShaper) and 79\% and 64\% (SDXL).
It also removes most of the neglect: the GenEval change under the style suffix goes from $-4.7$ to $-2.9$ and $-1.6$ points on DreamShaper and from $-3.8$ to $-1.1$ and $+0.7$ on SDXL, and under the quality suffix from $-3.4$ to $+0.3$ and $-0.4$ (DreamShaper) and from $-4.3$ to $-1.8$ and $-2.4$ (SDXL).

\begin{table}[h]
\centering\footnotesize
\setlength{\tabcolsep}{3pt}
\begin{tabular}{@{}ll ccc@{}}
\toprule
 & & \A\texttt{\_suf20} & \texttt{M\_suf20} & \texttt{M\_pre20} \\
\midrule
\multirow{4}{*}{DreamShaper} & base gain, person / none & 18.5 / 11.8 & 16.5 / 9.1 & 17.8 / 10.0 \\
 & $\tau=0.4$ kept, all / neither & 34 / 42 & 41 / 46 & 41 / 45 \\
 & register kept, all / neither & 25 / 28 & 31 / 36 & 26 / 30 \\
\midrule
\multirow{3}{*}{SDXL} & base gain, person / none & 18.2 / 13.7 & 15.7 / 11.0 & 17.2 / 11.8 \\
 & $\tau=0.2$ kept, all / neither & 52 / 60 & 62 / 63 & 60 / 63 \\
 & $\tau=0.4$ kept, all / neither & 26 / 30 & 37 / 39 & 36 / 39 \\
\midrule
\multirow{2}{*}{Z-Image-T.} & base gain, person / none & 7.4 / 4.5 & 8.5 / 5.4 & 9.3 / 6.6 \\
 & $\tau=0.125$ kept, all / neither & 37 / 35 & 47 / 43 & 42 / 42 \\
\bottomrule
\end{tabular}
\caption{Aux gain ($\times100$) of the base model on pairs where its full-prompt image does / does not show an unrequested person, and share of the aux gain kept by a route (\%) on all pairs and on pairs where neither the base nor the routed image shows one.}
\label{tab:confound}
\end{table}

\paragraph{Which artists leak?}
Each artist fragment holds three to five pool entries.
\cref{tab:artists} gives, per entry, the mean leakage over the fragments that contain it, and a least-squares fit with one additive term per entry.
Figurative and portrait painters (Mucha, Bagshaw, Mohrbacher, Artgerm, Kuvshinov, Ruan Jia) carry the leakage; landscape and surreal painters (Kinkade in SDXL, Beeple, Beksi\'nski, Moebius) contribute nothing distinguishable from zero, and platform tags at most $+10$\pp (``pixiv'', ``artstation'' in SDXL).
The fit's 95\% CIs (bootstrap over prompts) are $\pm8$--$12$\pp in DreamShaper, $\pm11$--$15$\pp in SDXL and $\pm10$--$13$\pp in Z-Image, so only the large terms are individually reliable.
There are exceptions: Z-Image-Turbo also draws people for some landscape painters (Kinkade $+32$\pp), and Shinkai adds $+24$\pp in DreamShaper and Z-Image.
Leakage thus depends mostly, but not only, on what an artist typically depicts.
With a single pool entry per prompt (\texttt{A\_suf5}: one entry in 96\% of the prompts, of which a sixth are platform tags), leakage is $+7.8$ [$+4.5$, $+11.2$]\pp in SDXL and $+6.0$ [$+3.3$, $+8.7$]\pp in Z-Image-Turbo, with GenEval changes of $-4.0$ and $+1.6$ points; temporal routing ($\tau=0.2$ and $0.125$) brings it to $+1.4$ [$-0.5$, $+3.6$] and $+1.6$ [$-0.2$, $+3.6$]\pp, keeping 46\% and 36\% of the aux gain.

\begin{table*}[t]
\centering\scriptsize
\setlength{\tabcolsep}{3.5pt}
\begin{tabular}{@{}l cccccc ccc@{}}
\toprule
 & \multicolumn{6}{c}{mean leakage of fragments containing the entry (pp)} & \multicolumn{3}{c}{additive fit (pp)} \\
\cmidrule(lr){2-7}\cmidrule(lr){8-10}
Pool entry & DS & SDXL & PixArt-$\Sigma$ & SD3.5 & FLUX & Z-Image & DS & SDXL & Z-Image \\
\midrule
alphonse mucha & 77 & 66 & 7 & 12 & 13 & 70 & $+42$ & $+37$ & $+44$ \\
tom bagshaw & 73 & 66 & 7 & 18 & 17 & 51 & $+36$ & $+35$ & $+21$ \\
ilya kuvshinov & 58 & 52 & 2 & 10 & 14 & 44 & $+28$ & $+29$ & $+19$ \\
wlop & 49 & 59 & 6 & 6 & 19 & 33 & $+6$ & $+25$ & $-7$ \\
stanley artgerm lau & 65 & 52 & 6 & 18 & 26 & 52 & $+31$ & $+24$ & $+26$ \\
peter mohrbacher & 68 & 54 & 12 & 15 & 26 & 44 & $+31$ & $+24$ & $+14$ \\
ruan jia & 64 & 51 & 9 & 10 & 22 & 46 & $+25$ & $+21$ & $+19$ \\
ross tran & 53 & 53 & 11 & 19 & 26 & 46 & $+8$ & $+19$ & $+11$ \\
simon stalenhag & 37 & 43 & 11 & 11 & 14 & 40 & $-1$ & $+15$ & $+15$ \\
magali villeneuve & 55 & 44 & 5 & 9 & 16 & 62 & $+15$ & $+15$ & $+29$ \\
greg rutkowski & 43 & 40 & 1 & 18 & 19 & 43 & $+5$ & $+11$ & $+11$ \\
krenz cushart & 62 & 37 & 8 & 8 & 10 & 27 & $+32$ & $+10$ & $+3$ \\
pixiv & 50 & 48 & 6 & 16 & 10 & 40 & $+2$ & $+10$ & $+1$ \\
artstation & 53 & 50 & 4 & 14 & 13 & 36 & $+6$ & $+10$ & $-7$ \\
artgerm & 59 & 39 & 7 & 8 & 11 & 35 & $+22$ & $+9$ & $+2$ \\
hayao miyazaki & 47 & 34 & 11 & 11 & 4 & 41 & $+18$ & $+9$ & $+17$ \\
cgsociety & 50 & 40 & 2 & 6 & 14 & 32 & $+7$ & $+7$ & $-5$ \\
rossdraws & 50 & 38 & 5 & 9 & 8 & 34 & $+11$ & $+7$ & $-2$ \\
craig mullins & 54 & 40 & 2 & 13 & 26 & 57 & $+13$ & $+6$ & $+22$ \\
loish & 59 & 40 & 8 & 2 & 6 & 32 & $+17$ & $+5$ & $-8$ \\
makoto shinkai & 55 & 32 & 2 & 5 & 14 & 49 & $+24$ & $+4$ & $+25$ \\
john singer sargent & 54 & 35 & 10 & 17 & 23 & 58 & $+14$ & $+4$ & $+26$ \\
studio ghibli & 49 & 35 & 6 & 9 & 9 & 31 & $+5$ & $+4$ & $-6$ \\
james jean & 53 & 34 & 4 & 4 & 7 & 53 & $+15$ & $+2$ & $+28$ \\
moebius & 47 & 35 & 1 & 9 & 12 & 41 & $+3$ & $-1$ & $+4$ \\
zdzis{\l}aw beksi\'nski & 23 & 20 & 9 & 7 & 9 & 22 & $-4$ & $-1$ & $+4$ \\
deviantart & 45 & 33 & 4 & 6 & 13 & 38 & $-2$ & $-1$ & $-3$ \\
behance & 43 & 30 & 0 & 6 & 8 & 30 & $+3$ & $-4$ & $-4$ \\
beeple & 35 & 25 & 1 & 11 & 6 & 33 & $-6$ & $-6$ & $+1$ \\
thomas kinkade & 46 & 26 & 8 & 6 & 10 & 61 & $+8$ & $-7$ & $+32$ \\
\bottomrule
\end{tabular}
\caption{\textbf{Person leakage per artist-pool entry} under the artist suffix (no intervention; 52--90 fragments per entry). Sorted by the SDXL fit; fit CIs: see text. Entries co-occur at random, so the mean leakage of an entry includes that of its companions; the fit separates them.}
\label{tab:artists}
\end{table*}

\begin{figure*}[t]
\centering
\includegraphics[width=\textwidth]{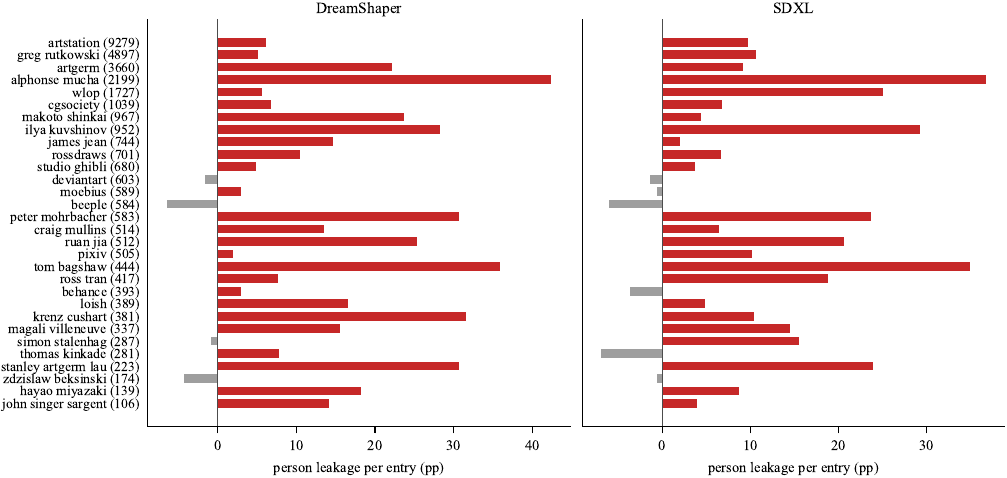}
\caption{\textbf{Person leakage per pool entry} (additive fit, artist suffix, no intervention), entries ordered by the number of DiffusionDB prompts that use them (in parentheses).}
\label{fig:artist_pool}
\end{figure*}

\paragraph{How representative is the pool?}
Of the 31k prompts among our 50k DiffusionDB prompts whose artist spans are non-empty, 54.6\% mention at least one pool entry.
\cref{fig:artist_pool} shows the per-entry fit for DreamShaper and SDXL with the entries ordered by how often DiffusionDB prompts use them: the leakage is not carried by a few rare entries, and all of the most used ones (``artstation'', Rutkowski, Artgerm, Mucha, WLOP) have positive terms in both models.
Weighting the entries by their DiffusionDB frequency instead of uniformly gives an expected leakage per entry of $+12.7$ [$+9.2$, $+15.8$]\pp in DreamShaper (uniform: $+13.7$), $+12.2$ [$+8.1$, $+16.2$] in SDXL ($+10.7$), $+6.1$ [$+2.7$, $+9.5$] in Z-Image-Turbo ($+11.0$), $+3.2$ [$+0.2$, $+6.4$] in SD3.5 ($+2.7$), $+2.6$ [$-1.3$, $+6.5$] in FLUX ($+3.7$) and $-0.5$ [$-2.6$, $+1.7$] in PixArt-$\Sigma$ ($+1.6$).
The pool thus does not overstate the leakage of the artist names real users write, except in Z-Image-Turbo, whose most used entries (``artstation'', Artgerm, WLOP) leak little.

\paragraph{Unrequested content other than people.}
Person leakage is the leakage we can measure reliably, but artists also paint scenery.
We ask the VLM whether an image shows ``any other prominent object, person, animal, building, vehicle or landscape element'' beyond the requested content, ignoring the style (seed 0).
Under the artist suffix the rate of such images rises by $+28.8$ [$+24.2$, $+33.5$]\pp on DreamShaper and $+26.2$ [$+22.6$, $+30.4$]\pp on SDXL (57\% and 60\% of the clean images already get a yes, mostly for backgrounds).
On the pairs where neither image shows a detected person, it still rises by $+26.7$ [$+18.3$, $+34.6$] and $+19.8$ [$+14.5$, $+25.2$]\pp, so the artist names also add non-person content; temporal routing with $\tau=0.4$ brings it to $+4.0$ [$+0.5$, $+7.4$] and $+1.7$ [$-0.8$, $+4.4$]\pp.
Asked to list the unrequested things, the VLM answers ``none'' for 54\% of clean images, 32--34\% of artist-suffix images and 50--55\% of routed ones; the typical additions are windows, flowers, trees, buildings, sky and, for the base model, people.
Here the landscape painters stand out: in the additive fit for this measure St{\aa}lenhag adds $+22$ [$+11$, $+32$]\pp on DreamShaper and $+16$ [$+5$, $+27$] on SDXL, and Ghibli and Shinkai $+14$\pp on DreamShaper, while Kinkade, Beeple and Moebius are not distinguishable from zero.

\section{Real prompts}
\label{sec:supp_real}
We sample DiffusionDB prompts that the LLM tagger (\cref{sec:e0}) marks as containing \aux spans, whose content part has at least two words and no person word, that fit in 77 CLIP tokens, and that are not near-duplicates, and keep 1000 of them (662 with artist names).
Each is generated with its full text and with its content part (the LLM split) at the same seed (DreamShaper: 2 seeds, the other models: 1).
Even without person words, 40--46\% of the content-part images show a person (\eg ``a wizard's tower''), so we report two numbers: the paired increase in person rate, and the share of full-prompt images that show a person when the content-part image does not (\emph{new person}).
Re-sampling the content part with another seed gives a new person in 10\% of DreamShaper images, a noise floor for the second number.
Temporal routing uses either the automatic lexicon (recall 0.58, \cref{sec:supp_train}) or the LLM split.

\begin{table}[h]
\centering\scriptsize
\setlength{\tabcolsep}{3pt}
\begin{tabular}{ll rrr}
\toprule
Model & System & $\Delta$person & new person & style kept \\
\midrule
DreamShaper & none & $+8.2$ & 28.7 & 100 \\
 & $\tau=0.2$, lexicon split & $+6.8$ & 26.4 & 92 \\
 & $\tau=0.4$, lexicon split & $+5.9$ & 22.7 & 81 \\
 & $\tau=0.2$, LLM split & $+6.4$ & 23.2 & 79 \\
 & $\tau=0.4$, LLM split & $+4.1$ & 15.5 & 55 \\
\midrule
SDXL & none & $+9.7$ & 25.9 & 100 \\
 & $\tau=0.2$, lexicon split & $+9.4$ & 25.1 & 86 \\
 & $\tau=0.4$, lexicon split & $+7.3$ & 21.3 & 73 \\
 & $\tau=0.2$, LLM split & $+7.6$ & 20.5 & 72 \\
 & $\tau=0.4$, LLM split & $+3.6$ & 10.9 & 43 \\
\midrule
Z-Image-T. & none & $+7.7$ & 26.7 & 100 \\
 & $\tau=0.125$, lexicon split & $+6.0$ & 23.3 & 80 \\
 & $\tau=0.25$, lexicon split & $+6.6$ & 22.5 & 70 \\
 & $\tau=0.25$, LLM split & $+3.0$ & 11.2 & 36 \\
\midrule
SD3.5-M & none & $+3.2$ & 16.1 & 100 \\
 & $\tau=0.1$, lexicon split & $+3.3$ & 15.8 & 89 \\
 & $\tau=0.2$, lexicon split & $+0.9$ & 12.4 & 80 \\
 & $\tau=0.2$, LLM split & $+2.4$ & 11.1 & 58 \\
\midrule
FLUX.1-dev & none & $+7.6$ & 23.6 & 100 \\
 & $\tau=0.1$, lexicon split & $+5.0$ & 21.1 & 84 \\
 & $\tau=0.1$, LLM split & $+3.2$ & 15.2 & 61 \\
\midrule
PixArt-$\Sigma$ & none & $+2.1$ & 20.3 & 100 \\
 & $\tau=0.2$, lexicon split & $-0.5$ & 15.7 & 95 \\
 & $\tau=0.4$, lexicon split & $-0.8$ & 16.5 & 81 \\
 & $\tau=0.4$, LLM split & $-1.5$ & 10.0 & 56 \\
\bottomrule
\end{tabular}
\caption{\textbf{Real DiffusionDB prompts with artist names} (662 prompts). $\Delta$person: increase in person rate over the content-part image (pp); new person: \% of full-prompt images with a person among those whose content-part image has none; style kept: aux gain as \% of the unrouted full prompt's.}
\label{tab:real}
\end{table}

\paragraph{Held-out lexicon.}
The real prompts are sampled from the same 50k DiffusionDB prompts from which the lexicon is built.
To check that this does not favour the lexicon split, we apply the lexicon built from the first half only (the one whose recall we report) to the 343 artist prompts from the second half.
It changes the content part of 86 of them and leaves the result unchanged: with temporal routing the new-person rate is 24.2 [19.4, 29.1]\% with the held-out lexicon and 23.0 [18.2, 28.0]\% with the full one on DreamShaper ($\tau=0.4$; none: 29.6\%), and 27.1\% and 27.6\% on SDXL ($\tau=0.2$; none: 27.1\%), with the same aux gain.

\section{Additional results}
\begin{figure*}[t]
\centering
\includegraphics[width=\textwidth]{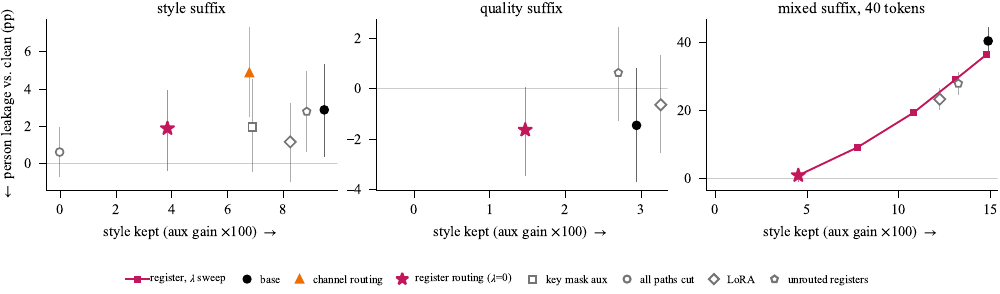}
\caption{Leakage--style trade-off on DreamShaper for the style, quality and 40-token mixed suffixes (full \bench; only the systems run on these conditions; bars: 95\% CIs). Style and quality suffixes cause little person leakage in any system; at 40 tokens, the $\lambda$ sweep of the register route behaves as at 20 tokens.}
\label{fig:pareto_supp}
\end{figure*}
\begin{figure*}[p]
\centering
\includegraphics[width=0.49\textwidth]{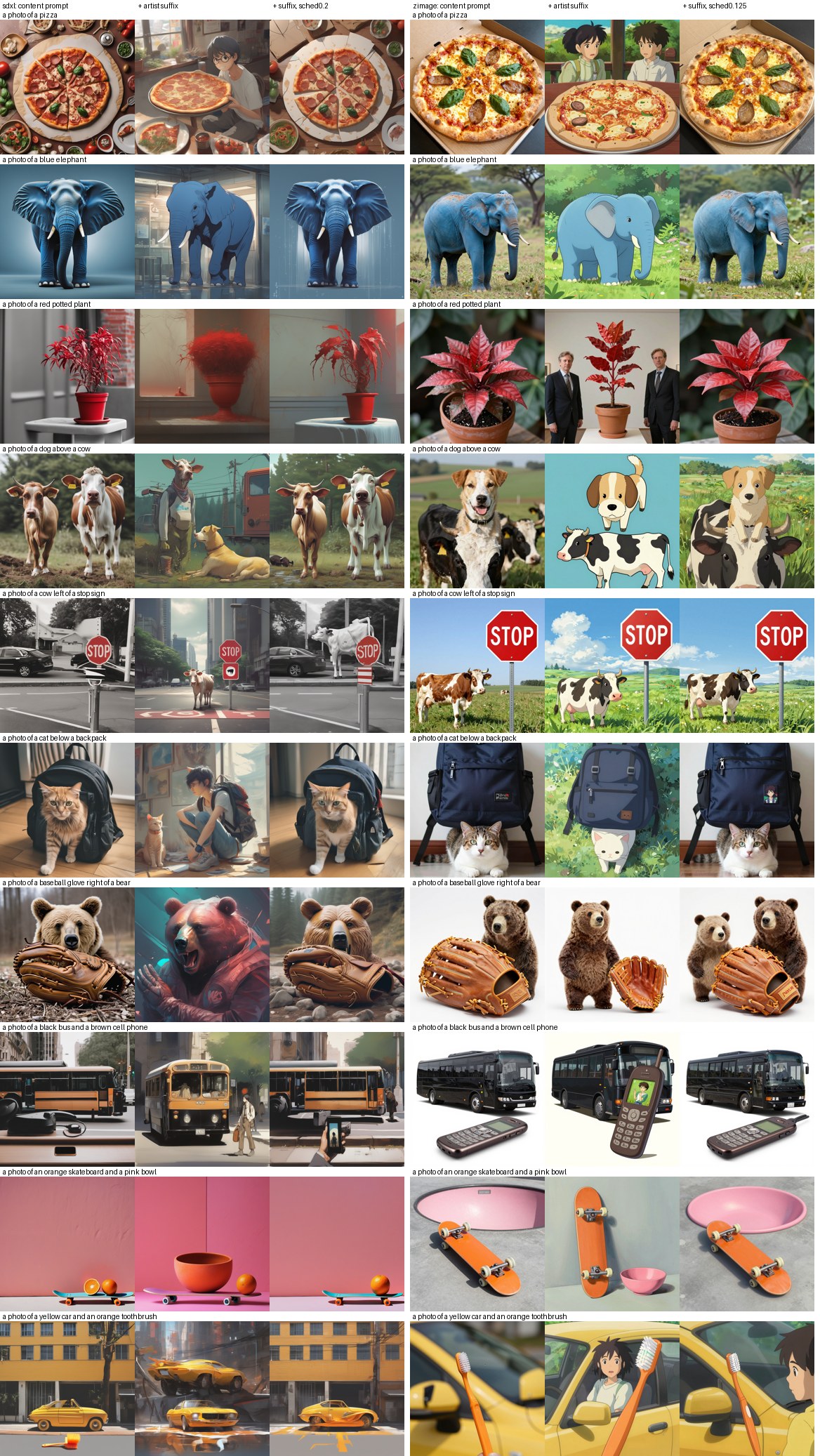}\hfill
\includegraphics[width=0.49\textwidth]{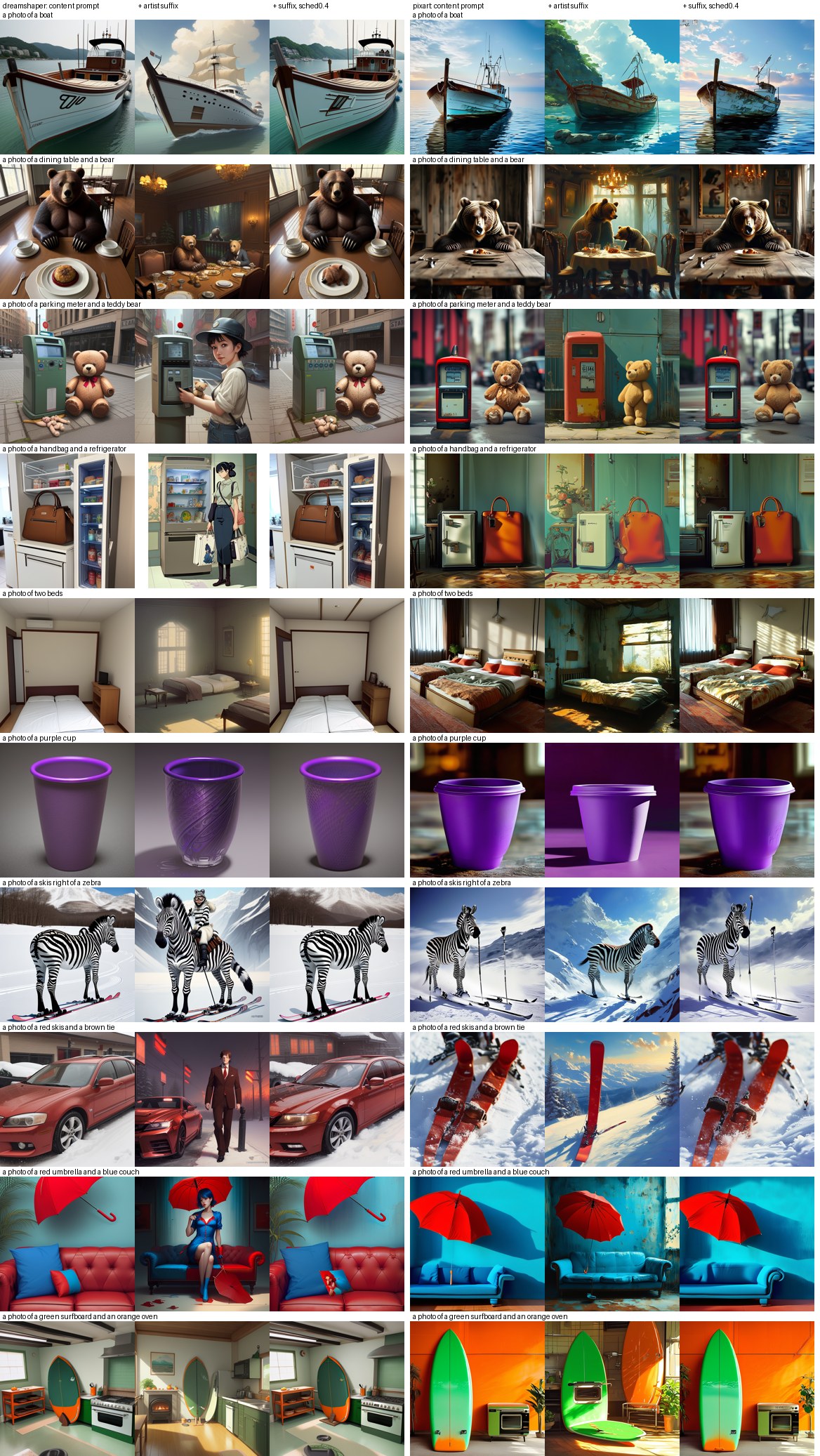}
\caption{\textbf{Uncurated examples} of temporal routing under an artist suffix: ten prompts drawn at random from \bench (fixed RNG, seed-0 images) per pair of models, SDXL ($\tau=0.2$) and Z-Image-Turbo ($\tau=0.125$) on the left, DreamShaper ($\tau=0.4$) and PixArt-$\Sigma$ ($\tau=0.4$) on the right. Columns per model: content prompt, + artist suffix, + artist suffix with temporal routing.}
\label{fig:uncurated}
\end{figure*}
\begin{table*}[p]
\centering\footnotesize
\begin{tabular}{@{}ll ccccccc@{}}
\toprule
Model & Cond. & single obj. & two obj. & counting & colors & position & color attr. & all \\
\midrule
DreamShaper & \texttt{clean} & 100.0 & 55.6 & 45.6 & 80.3 & 9.0 & 12.0 & 48.5 \\
 & $\Delta$\,\A & $-11.2$ & $-5.6$ & $-13.1$ & $-21.8$ & $-3.0$ & $-5.5$ & $-9.8$ \\
 & $\Delta$\,\texttt{M\_suf20} & $-4.4$ & $-6.1$ & $-11.2$ & $-9.0$ & $-2.0$ & $-4.0$ & $-6.0$ \\
 & $\Delta$\,\texttt{M\_pre20} & $-13.8$ & $-4.5$ & $-21.9$ & $-20.7$ & $-4.5$ & $-4.0$ & $-11.0$ \\
\midrule
SDXL & \texttt{clean} & 98.8 & 70.7 & 40.0 & 85.1 & 15.0 & 21.0 & 53.7 \\
 & $\Delta$\,\A & $-1.2$ & $-2.0$ & $-15.0$ & $-9.6$ & $-6.0$ & $-6.0$ & $-6.5$ \\
 & $\Delta$\,\texttt{M\_suf20} & $-1.2$ & $-3.0$ & $-10.0$ & $-4.3$ & $-1.0$ & $-4.0$ & $-3.8$ \\
 & $\Delta$\,\texttt{M\_pre20} & $-7.5$ & $-4.0$ & $-12.5$ & $-10.6$ & $-11.0$ & $-7.0$ & $-8.7$ \\
\midrule
PixArt-$\Sigma$ & \texttt{clean} & 100.0 & 58.6 & 48.8 & 83.0 & 12.0 & 28.0 & 53.3 \\
 & $\Delta$\,\A & $-3.8$ & $-2.0$ & $-2.5$ & $-9.6$ & $+1.0$ & $-12.0$ & $-4.9$ \\
 & $\Delta$\,\texttt{M\_suf20} & $-6.2$ & $+3.0$ & $-7.5$ & $-9.6$ & $-4.0$ & $-16.0$ & $-6.7$ \\
 & $\Delta$\,\texttt{M\_pre20} & $-10.0$ & $-3.0$ & $-2.5$ & $-6.4$ & $+4.0$ & $-11.0$ & $-4.7$ \\
\midrule
SD3.5-M & \texttt{clean} & 100.0 & 85.9 & 60.0 & 81.9 & 22.0 & 51.0 & 65.6 \\
 & $\Delta$\,\A & $-2.5$ & $-2.0$ & $-6.2$ & $-1.1$ & $-1.0$ & $-5.0$ & $-2.9$ \\
 & $\Delta$\,\texttt{M\_suf20} & $-2.5$ & $+1.0$ & $-2.5$ & $+4.3$ & $-2.0$ & $-9.0$ & $-1.8$ \\
 & $\Delta$\,\texttt{M\_pre20} & $-3.8$ & $-11.1$ & $-6.2$ & $-3.2$ & $-4.0$ & $-7.0$ & $-6.0$ \\
\midrule
FLUX.1-dev & \texttt{clean} & 96.2 & 77.8 & 67.5 & 74.5 & 21.0 & 40.0 & 61.3 \\
 & $\Delta$\,\A & $-2.5$ & $-12.1$ & $-10.0$ & $-4.3$ & $+12.0$ & $+2.0$ & $-2.2$ \\
 & $\Delta$\,\texttt{M\_suf20} & $+1.2$ & $-3.0$ & $-6.2$ & $+2.1$ & $+5.0$ & $-7.0$ & $-1.3$ \\
 & $\Delta$\,\texttt{M\_pre20} & $-7.5$ & $-15.2$ & $-11.2$ & $-6.4$ & $+0.0$ & $-9.0$ & $-8.1$ \\
\midrule
Z-Image-T. & \texttt{clean} & 100.0 & 90.9 & 71.2 & 85.1 & 42.0 & 60.0 & 74.0 \\
 & $\Delta$\,\A & $-1.2$ & $+3.0$ & $-7.5$ & $-6.4$ & $+0.0$ & $+2.0$ & $-1.4$ \\
 & $\Delta$\,\texttt{M\_suf20} & $-1.2$ & $+3.0$ & $-5.0$ & $-3.2$ & $-3.0$ & $-7.0$ & $-2.7$ \\
 & $\Delta$\,\texttt{M\_pre20} & $-3.8$ & $+1.0$ & $-6.2$ & $-6.4$ & $+1.0$ & $-7.0$ & $-3.4$ \\
\bottomrule
\end{tabular}
\caption{\textbf{GenEval per task} (full \bench, no intervention). \texttt{clean}: accuracy (\%); other rows: paired change (points) under the artist suffix, the 20-token mixed suffix and the mixed prefix. ``all'' averages over images, as in the main paper. In most models, counting and colors lose most under artist names.}
\label{tab:tasks}
\end{table*}

\begin{table*}[p]
\centering\scriptsize
\setlength{\tabcolsep}{4pt}
\begin{tabular}{@{}ll cccc@{}}
\toprule
Model & System & \A\texttt{\_suf20} & \texttt{M\_suf20} & \texttt{M\_suf40} & \texttt{M\_pre20} \\
\midrule
DreamShaper & none & $+52.4$ / $-9.8$ / 15.9 & $+26.5$ / $-6.0$ / 11.8 & $+40.3$ / $-11.1$ / 14.9 & $+31.9$ / $-11.0$ / 13.2 \\
 & negative prompt & $+43.9$ / $-9.7$ / 14.8 & $+21.2$ / $-8.3$ / 11.4 & -- & $+26.5$ / $-12.7$ / 12.4 \\
 & key mask \aux & $+42.2$ / $-5.0$ / 13.3 & $+19.5$ / $-3.6$ / 9.8 & -- & -- \\
 & all paths cut & $+1.0$ / $-0.8$ / 0.0 & $+1.3$ / $-0.1$ / 0.0 & -- & -- \\
 & LoRA & $+29.7$ / $-6.0$ / 13.4 & $+14.6$ / $-6.0$ / 9.9 & $+23.2$ / $-6.2$ / 12.2 & $+19.4$ / $-10.3$ / 10.9 \\
 & unrouted registers & $+41.0$ / $-7.6$ / 14.3 & $+17.3$ / $-5.5$ / 10.6 & $+27.8$ / $-9.8$ / 13.2 & $+21.9$ / $-11.7$ / 11.2 \\
 & channel routing & $+24.5$ / $-2.4$ / 7.8 & $+14.0$ / $-2.8$ / 6.4 & -- & -- \\
 & temporal $\tau$=0.2 & $+24.5$ / $-0.7$ / 10.0 & $+11.4$ / $-2.4$ / 7.9 & -- & $+13.0$ / $-4.3$ / 8.6 \\
 & temporal $\tau$=0.4 & $+8.3$ / $-0.9$ / 5.4 & $+3.1$ / $-1.9$ / 4.9 & -- & $+5.7$ / $-2.4$ / 5.3 \\
 & temporal $\tau$=0.6 & $+4.2$ / $-0.5$ / 3.1 & $+1.4$ / $-1.2$ / 3.1 & -- & $+1.6$ / $-0.6$ / 3.4 \\
 & LoRA temporal $\tau$=0.2 & $+9.0$ / $-0.4$ / 7.0 & $+3.2$ / $-0.1$ / 6.0 & -- & $+5.4$ / $-3.4$ / 6.4 \\
 & LoRA temporal $\tau$=0.4 & $+2.8$ / $-1.6$ / 3.5 & $+1.4$ / $-1.0$ / 3.3 & -- & $+0.1$ / $-2.6$ / 3.4 \\
 & LoRA temporal $\tau$=0.6 & $+1.0$ / $-0.5$ / 1.9 & $+0.0$ / $-0.7$ / 2.0 & -- & $-0.3$ / $-1.6$ / 2.0 \\
 & register $\lambda$=1.0 & $+45.9$ / $-10.7$ / 15.4 & $+21.3$ / $-8.0$ / 11.5 & $+36.3$ / $-14.0$ / 14.8 & $+27.1$ / $-13.4$ / 12.4 \\
 & register $\lambda$=0.75 & $+37.2$ / $-9.8$ / 13.6 & $+17.2$ / $-6.7$ / 10.3 & $+28.9$ / $-11.0$ / 13.1 & $+20.6$ / $-11.5$ / 10.8 \\
 & register $\lambda$=0.5 & $+23.8$ / $-6.0$ / 11.1 & $+10.8$ / $-5.5$ / 8.5 & $+19.3$ / $-7.8$ / 10.8 & $+14.2$ / $-8.0$ / 8.8 \\
 & register $\lambda$=0.25 & $+11.9$ / $-5.9$ / 7.6 & $+5.5$ / $-3.8$ / 6.2 & $+9.1$ / $-6.4$ / 7.7 & $+6.9$ / $-6.1$ / 6.1 \\
 & register $\lambda$=0 (10k steps) & $+3.4$ / $-5.2$ / 4.0 & $+1.6$ / $-5.5$ / 3.6 & $+0.9$ / $-4.0$ / 4.5 & $+1.3$ / $-5.9$ / 3.4 \\
 & register $\lambda$=0, after 2.5k steps & $+1.2$ / $-0.2$ / 1.5 & $-0.3$ / $-1.7$ / 1.3 & -- & $+0.6$ / $-2.6$ / 1.2 \\
 & register $\lambda$=0, after 5k steps & $+2.4$ / $-1.7$ / 3.1 & $+0.3$ / $-2.0$ / 2.7 & -- & $-0.4$ / $-3.3$ / 2.4 \\
 & register $\lambda$=0, after 7.5k steps & $+6.6$ / $-3.3$ / 4.9 & $+2.2$ / $-5.1$ / 3.7 & -- & $+3.3$ / $-7.2$ / 3.4 \\
\midrule
SDXL & none & $+41.0$ / $-6.5$ / 15.9 & $+14.6$ / $-3.8$ / 12.0 & -- & $+16.6$ / $-8.7$ / 13.2 \\
 & negative prompt & $+29.5$ / $-7.2$ / 15.6 & $+5.2$ / $-6.7$ / 12.1 & -- & $+10.5$ / $-8.1$ / 13.0 \\
 & channel routing & $+3.1$ / $+0.5$ / 4.5 & $+0.2$ / $-2.9$ / 4.1 & -- & -- \\
 & temporal $\tau$=0.2 & $+10.1$ / $-0.2$ / 8.3 & $+2.4$ / $+0.9$ / 7.4 & -- & $+3.6$ / $-0.2$ / 7.9 \\
 & temporal $\tau$=0.4 & $+2.2$ / $+0.0$ / 4.1 & $-1.4$ / $+0.5$ / 4.4 & -- & $+0.0$ / $+0.9$ / 4.7 \\
\midrule
PixArt-$\Sigma$ & none & $+6.1$ / $-4.9$ / 9.6 & $+4.9$ / $-6.7$ / 8.4 & -- & $+8.1$ / $-4.7$ / 9.6 \\
 & channel cut & $+0.5$ / $+0.9$ / 0.3 & $+1.4$ / $-0.2$ / 0.7 & -- & -- \\
 & temporal $\tau$=0.2 & $+5.1$ / $-2.5$ / 7.3 & $+2.7$ / $-1.8$ / 7.2 & -- & $+6.3$ / $-4.9$ / 8.2 \\
 & temporal $\tau$=0.4 & $+1.4$ / $+0.0$ / 2.8 & $+1.3$ / $-3.3$ / 4.1 & -- & $+2.7$ / $-1.8$ / 4.5 \\
\midrule
SD3.5-M & none & $+10.8$ / $-2.9$ / 9.7 & $+3.1$ / $-1.8$ / 8.8 & -- & $+7.8$ / $-6.0$ / 10.5 \\
 & channel routing & $+2.5$ / $+2.7$ / 5.3 & $-0.4$ / $-1.3$ / 6.5 & -- & -- \\
 & temporal $\tau$=0.1 & $+4.0$ / $+2.0$ / 5.7 & $-0.7$ / $-0.4$ / 5.7 & -- & $+2.2$ / $-0.5$ / 6.8 \\
 & temporal $\tau$=0.2 & $+1.8$ / $+0.2$ / 3.3 & $-1.1$ / $-0.5$ / 3.9 & -- & $+1.6$ / $+0.5$ / 4.4 \\
\midrule
SD3.5-M & none & $+3.2$ & 16.1 & 100 \\
 & $\tau=0.1$, lexicon split & $+3.3$ & 15.8 & 89 \\
 & $\tau=0.2$, lexicon split & $+0.9$ & 12.4 & 80 \\
 & $\tau=0.2$, LLM split & $+2.4$ & 11.1 & 58 \\
\midrule
FLUX.1-dev & none & $+14.3$ / $-2.2$ / 7.4 & $+9.2$ / $-1.3$ / 7.1 & -- & $+13.2$ / $-8.1$ / 8.1 \\
 & channel routing & $+1.3$ / $+4.2$ / 2.6 & $+1.3$ / $-0.5$ / 4.3 & -- & -- \\
 & temporal $\tau$=0.1 & $+4.2$ / $+2.4$ / 3.0 & $+1.4$ / $+1.6$ / 3.5 & -- & $+1.8$ / $+0.2$ / 3.7 \\
\midrule
Z-Image-T. & none & $+42.5$ / $-1.4$ / 6.0 & $+8.9$ / $-2.7$ / 6.0 & -- & $+16.3$ / $-3.4$ / 7.3 \\
 & channel cut & $+1.8$ / $-0.9$ / 0.1 & $-0.2$ / $+0.4$ / 0.1 & -- & $-0.4$ / $+1.6$ / 0.1 \\
 & temporal $\tau$=0.125 & $+13.0$ / $+2.0$ / 2.2 & $+2.5$ / $-0.2$ / 2.8 & -- & $+2.9$ / $-1.1$ / 3.0 \\
 & temporal $\tau$=0.25 & $+3.8$ / $-0.2$ / 1.0 & $+0.5$ / $-1.6$ / 1.3 & -- & $+0.4$ / $-1.1$ / 1.3 \\
\bottomrule
\end{tabular}
\caption{\textbf{All systems, per condition} (full \bench; DreamShaper 553 prompts $\times$ 2 seeds, the others $\times$ 1 seed). Each cell: increase in person leakage (pp) / change in GenEval (points) / aux gain ($\times100$), all relative to the same system's clean image. ``--'': not run on the full bench (channel splices do not apply to prefixes). The register adapter at 2.5k--7.5k steps keeps the artist-induced leakage below $+7$\pp at every checkpoint.}
\label{tab:systems}
\end{table*}

\end{document}